\documentclass[letterpaper]{article}
\usepackage{aaai2027}
\usepackage[hyphens]{url}
\usepackage{graphicx}
\usepackage{natbib}
\usepackage{caption}
\usepackage{algorithm}
\usepackage{algorithmic}
\usepackage{multirow}
\usepackage{overpic}
\usepackage{amsthm}
\usepackage{booktabs}

\usepackage{amsmath,amsfonts,bm}

\def\eqref#1{equation~\ref{#1}}
\def\1{\bm{1}}

\DeclareMathAlphabet{\mathsfit}{\encodingdefault}{\sfdefault}{m}{sl}
\SetMathAlphabet{\mathsfit}{bold}{\encodingdefault}{\sfdefault}{bx}{n}

\makeatletter
\newcommand{\rmnum}[1]{\romannumeral #1}
\newcommand{\Rmnum}[1]{\expandafter\@slowromancap\romannumeral #1@}
\makeatother
\newtheorem{theorem}{Theorem}
\newtheorem{lemma}{Lemma}
\newtheorem{assumption}{Assumption}

\newcommand{\fs}[1]{\scriptsize $\pm$#1}
\newif\ifextended
\extendedtrue
\title{Accelerating Discrete Langevin Samplers via Continuous \\Intermediates}

\author{
    Guangyu Li\textsuperscript{\rm 1},
    Ruqi Zhang\textsuperscript{\rm 1}\corresponding
}
\affiliations{
    \textsuperscript{\rm 1}Department of Computer Science, Purdue University\\
    li5690@purdue.edu, ruqiz@purdue.edu
}

\begin{document}

\maketitle

\begin{abstract}
Sampling from discrete distributions remains a challenge in machine learning, with traditional Markov Chain Monte Carlo (MCMC) methods such as Gibbs sampling suffering from inefficiency due to single-coordinate updates. Recent gradient-based discrete samplers have improved performance but remain constrained by the original discrete structures, which hinder convergence. To address this issue, we propose a hybrid approach that enables more informed proposals by introducing a continuous exploratory intermediate before the discrete update. This method, called \emph{Discrete Langevin Samplers via Continuous Intermediates} (cDLS), bridges the gap between discrete and continuous sampling and significantly accelerates convergence while maintaining theoretical guarantees. We develop variants of cDLS to ensure broad applicability, including unadjusted and Metropolis-adjusted versions. Experiments on Ising models, restricted Boltzmann machines, deep energy-based models, and Bayesian binary neural networks validate the superior performance of cDLS compared to existing methods. Our results highlight the potential of hybrid continuous-discrete exploration for advancing general discrete sampling.

\end{abstract}

\section{Introduction}
\label{intro} 
Discrete random variables are pervasive, from text data to complex genetic sequences~\citep{eddy2004what,wainwright2008graphical,vaswani2017attention}. With the rapid progress of machine learning, the demand for effective sampling algorithms tailored to discrete distributions has become both urgent and essential. Markov Chain Monte Carlo (MCMC) remains a cornerstone for sampling from complex distributions, where its effectiveness highly depends on the proposal distribution. Among MCMC methods, Gibbs sampling~\citep{geman1984stochastic} is particularly popular for discrete distributions, yet its efficiency suffers in high-dimensional settings due to its coordinate-wise update scheme. To address this limitation, recent works have incorporated gradient information into discrete sampling, enabling more effective exploration and faster convergence~\citep{grathwohl2021oops,zhang22_dlp,sun2021path,sun_any-scale_2023,pmlr-v206-sun23f,pmlr-v206-xiang23a,pynadath_gradient-based_2024}. These methods have demonstrated strong empirical performance and important theoretical guarantees, advancing the state of the art in high-dimensional discrete sampling.
 
Although existing gradient-based discrete samplers benefit from differentiable extensions of the energy function, their updates remain confined to the discrete domain, preventing full exploitation of the underlying smooth geometry. To fully harness smooth structure, we propose a hybrid method, \emph{Discrete Langevin Samplers via Continuous Intermediates} (cDLS), which introduces continuous intermediates to enhance gradient-based discrete samplers, including discrete Langevin methods \citep{zhang22_dlp}.

\begin{figure*}[t]
\begin{center}
%\framebox[4.0in]{$\;$}
\includegraphics[width=0.95\textwidth]{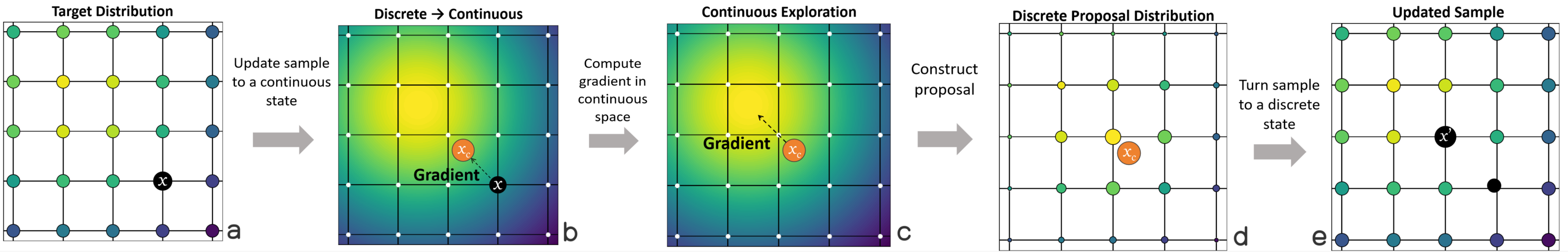}
\end{center}
\caption{Overview of the proposed cDLS. Starting from a discrete state, the sampler performs a continuous update using gradient, then constructs a discrete proposal using discrete Langevin, and finally transitions to a new discrete state.}
\label{visualize}
\end{figure*}

By bridging discrete and continuous domains, cDLS leverages geometric insights from continuous Langevin dynamics while preserving exact discrete updates. This hybrid design enables geometry-aware large moves and faster mixing, substantially improving convergence across various experiments. A visualization of this process is shown in Figure~\ref{visualize}. Notably, our framework is general and can be integrated with a wide range of gradient-based discrete samplers. For clarity and brevity, we primarily focus our discussion on the Discrete Langevin Sampler\footnote{Our framework is general and can be readily applied to other gradient-based discrete samplers, such as Gibbs with Gradients (GWG)~\citep{grathwohl2021oops}. Due to space constraints, we present these extensions in the supplementary appendix.}, which serves as a representative example in the domain of discrete gradient-based sampling.

We summarize our contributions as follows:

\begin{itemize}
    \item We propose discrete Langevin samplers via continuous intermediates (cDLS), a novel hybrid sampling framework that leverages continuous exploration to accelerate discrete Langevin sampling.

    \item We establish theoretical guarantees for cDLS, including asymptotic correctness for log-quadratic distributions without Metropolis–Hastings correction and non-asymptotic convergence and inference guarantees for the MH-adjusted variant.

    \item We demonstrate the effectiveness of our proposed algorithm on several experiments, including Ising models, restricted Boltzmann machines, deep energy-based models, and binary Bayesian neural networks. Notably, cDLS can achieve strong performance and low bias even without the use of Metropolis-Hastings correction.
\end{itemize}

\section{Related Work}
\label{related}

\paragraph{Gradient-based Discrete Sampling}
Efficient sampling from high-dimensional discrete distributions remains challenging due to the lack of informative proposals and poor scalability of traditional methods. Gradient-based approaches, such as Gibbs with Gradients (GWG)\citep{grathwohl2021oops} approximate locally balanced proposals \citep{zanella_informed_2020} using first-order Taylor expansion to guide coordinate selection, significantly reducing computational cost. Then, \citet{sun2021path} introduced auxiliary path variables to extend local neighborhoods while maintaining gradient-based advantages. However, these methods still perform sequential updates and are limited by local neighborhood constraints. Inspired by Langevin dynamics in continuous space~\citep{roberts2002langevin}, \citet{zhang22_dlp} introduced a parallel update scheme for discrete sampling using a Langevin-like proposal. Follow-up works further extend this line by handling non-differentiable objectives~\citep{pmlr-v206-xiang23a} and refining proposal construction, scaling schemes, and tempering strategies~\citep{sun_any-scale_2023,NEURIPS2022_96c6f409,pynadath_gradient-based_2024,zheng2026exploring,liang2025enhancing,bach2025sampling,gissler2026adjusted}.
In contrast, our work aims to accelerate gradient-based discrete sampling by more fully exploiting the underlying continuous structure, rather than relying solely on gradients. This introduces a new way to utilize continuous information, bridging the gap between discrete and continuous sampling approaches.

\paragraph{Continuous Relaxation}
Incorporating gradients in the proposal has been a great success in continuous space, such as the Langevin algorithm, Hamiltonian Monte Carlo (HMC), and their variants~\citep{duane1987hybrid,neal2011mcmc}. To take advantage of this success, continuous relaxation is developed, which samples in a continuous space and then transforms the collected samples to the original discrete space~\citep{han2020stein,nishimura2020discontinuous}. As shown in previous work, this type of method usually does not scale to high-dimensional discrete distributions~\citep{grathwohl2021oops}. 
Relaxation-based methods conduct most sampling steps in the continuous space, with discretization applied only at the end. In contrast, our approach only incorporates a continuous intermediate step within each discrete update. This design preserves the discrete nature of the target space throughout the sampling process. The continuous intermediates in cDLS are not used to replace discrete sampling but instead act as local exploratory guides that improve discrete proposal construction then accelerate convergence.

\section{Preliminaries}
\label{pre}
We consider sampling from a discrete target distribution of the form:
\begin{equation}\label{dist}
        \pi(\theta) = \frac{1}{Z}\exp(U(\theta)),\quad \theta \in \Theta,
\end{equation}
where $\theta$ is a $d$-dimensional variable, $\Theta$ is a finite discrete variable domain, $U$ is the energy function, and $Z$ is the normalizing constant for $\pi$ to be a distribution. Throughout this paper, we adopt standard assumptions commonly used in gradient-based discrete sampling methods~\citep{grathwohl2021oops,sun2021path,zhang22_dlp}:
(1) the energy function $U$ admits a differentiable extension to $\mathbb{R}^d$;
(2) the discrete domain factorizes coordinate-wise as $\Theta = \prod_{i=1}^d \Theta_i$.

\paragraph{Langevin Dynamics in Continuous Space}
For a continuous target density proportional to $\exp(U(\theta))$, Langevin dynamics follow
\begin{equation}
    \mathrm{d}\theta_t = \nabla U(\theta_t)\,\mathrm{d}t + \sqrt{2}\,\mathrm{d}W_t,
\end{equation}
where $W_t$ is standard Brownian motion. A first-order Euler discretization with stepsize $\alpha$ gives the unadjusted Langevin algorithm (ULA),
\begin{equation}
    \theta_{t+1}
    =
    \theta_t + \frac{\alpha}{2}\nabla U(\theta_t)
    + \sqrt{\alpha}\,\xi_t,
    \quad
    \xi_t \sim \mathcal{N}(0,I).
\end{equation}
This update can be interpreted as a Gaussian proposal centered at $\theta_t + \frac{\alpha}{2}\nabla U(\theta_t)$ with covariance $\alpha I$, capturing both local gradient information and stochastic exploration. 

\paragraph{Discrete Langevin Proposal}
The Discrete Langevin Proposal (DLP)~\citep{zhang22_dlp} transfers this idea to a discrete domain by defining, for $\theta,\theta'\in\Theta$,
\begin{equation}
\label{eq:dlp_joint}
    q(\theta' \mid \theta)
    =
    \frac{
    \exp\!\left(
    -\frac{1}{2\alpha}
    \left\|
        \theta' - \theta - \frac{\alpha}{2}\nabla U(\theta)
    \right\|_2^2
    \right)}
    {Z_{\Theta}(\theta)} ,
\end{equation}
where $Z_{\Theta}(\theta)$ normalizes over $\Theta$. Under coordinate-wise factorization, this proposal becomes
\begin{equation}
\label{eq:dlp_coord}
\begin{aligned}
    q(\theta'_i \mid \theta)
    &\propto
    \exp\!\left(
        \frac{1}{2}\nabla U(\theta)_i(\theta'_i-\theta_i)
        - \frac{(\theta'_i-\theta_i)^2}{2\alpha}
    \right), \\
    &\theta'_i \in \Theta_i .
\end{aligned}
\end{equation}
DLP enables parallel gradient-informed discrete updates, but its proposals remain confined to the discrete domain. Thus, it cannot fully exploit the smooth geometry available from a differentiable extension of $U$. This observation motivates methods that bridge continuous and discrete dynamics, which we develop in the following sections.

\section{Discrete Langevin Sampler via Continuous Intermediates}
\label{cdls}
In this section, we introduce \emph{Discrete Langevin Samplers via Continuous Intermediates} (cDLS), a general framework for improving discrete Langevin sampling by inserting a short, gradient-guided excursion into continuous space between discrete updates. The central idea is to temporarily lift the dynamics from the discrete domain into a continuous auxiliary space, and then induce a discrete transition informed by this continuous intermediate.

\subsection{The Limitation of Purely Discrete Gradient-Based Samplers}
\label{sec:limitation}
Existing discrete gradient-based samplers~\citep{grathwohl2021oops,pmlr-v206-sun23f,zhang22_dlp} incorporate gradient information by defining proposal distributions directly over the discrete domain. While this preserves exact discreteness, it fundamentally restricts how smooth geometric information of the energy function can be utilized (see Figure~\ref{visualize}(a,d,e)).

In particular, discrete proposals are necessarily centered at a discrete state, and gradient information can only affect the relative probabilities assigned to nearby discrete configurations. Consequently, even when the underlying energy function exhibits strong smooth structure in the ambient continuous space, the induced Markov chain is unable to follow gradient-aligned directions beyond the immediate discrete neighborhood, as illustrated in Figure~\ref{visualize}(d).

This limitation becomes more pronounced in high-dimensional settings or in regions where the energy landscape is weakly curved, as informative descent or ascent directions may not align with discrete coordinate directions. As a result, purely discrete gradient-based samplers may suffer from slow exploration and reduced efficiency, despite access to gradient information (Figure~\ref{visualize}(e)).

These observations suggest that the main bottleneck lies not in the absence of gradient information, but in the restriction that gradient-guided updates must be realized entirely within the discrete domain. This motivates the introduction of an auxiliary continuous intermediate that allows gradient information to shape the dynamics more directly, while ultimately preserving discrete transitions.

\subsection{Continuous Intermediates via Gradient Flow}
\label{sec:ci}
Given the current discrete state $\theta \in \Theta$, we construct a \textbf{continuous intermediate} by extending $\theta$ into $\mathbb{R}^d$ along the gradient of the energy function. Concretely, we perform a single gradient ascent step:
\begin{equation}
\label{Eq:extend}
    \theta^{c}_{\text{raw}} = \theta + \frac{\alpha_0}{2} \nabla U(\theta),
\end{equation}
where $\alpha_0 > 0$ controls the strength of the continuous exploration. Since $\theta^{c}_{\text{raw}}$ may lie outside the relaxed feasible region, we project it onto a closed convex set $K \subseteq \mathbb{R}^d$ that contains $\Theta$:
\begin{equation}
\label{Eq:map}
    \theta^{c} = \operatorname{Proj}_{K}(\theta^{c}_{\text{raw}})
    = \arg\min_{y \in K} \| y - \theta^{c}_{\text{raw}} \|.
\end{equation}
The choice of $K$ is typically natural and problem-dependent. For example, when $\Theta = \{0,1\}^d$, we may take $K = [0,1]^d$. This projection prevents excessive drift away from the discrete domain and ensures that the continuous intermediate remains informative for subsequent discrete updates.

\subsection{Discrete Updates Induced by Continuous Intermediates}
\label{sec:proposal}

Given the continuous intermediate $\theta^c$, we construct a discrete proposal $\theta' \in \Theta$ by sampling from a distribution that is centered around $\theta^c$ and incorporates gradient information evaluated at this intermediate state. Intuitively, the continuous intermediate serves as a geometry-aware point from which discrete transitions are generated.

Specifically, we define the proposal distribution
\begin{equation}
\label{Eq:proposal}
    q(\theta' \mid \theta^c)
    =
    \frac{
        \exp\!\left(
            -\frac{1}{2\alpha}
            \left\|
                \theta' - \theta^c - \frac{\alpha}{2}\nabla U(\theta^c)
            \right\|^2
        \right)
    }{
        Z_{\Theta}(\theta^c)
    },
\end{equation}
where $\alpha > 0$ controls the stochasticity of the discrete update and $Z_{\Theta}(\theta^c)$ denotes the normalizing constant over the discrete domain $\Theta$.

When the discrete domain $\Theta$ factorizes across coordinates, the proposal further admits a product decomposition
\begin{equation}
\label{Eq:factorized}
    q(\theta' \mid \theta^c)
    =
    \prod_{i=1}^d q_i(\theta'_i \mid \theta^c),
\end{equation}
with coordinate-wise factors
\begin{equation}
\label{coo}
    q_i(\theta'_i \mid \theta^c)
    \propto
    \exp\!\left(
        \frac{1}{2}\nabla U(\theta^c)_i (\theta'_i - \theta^c_i)
        - \frac{(\theta'_i - \theta^c_i)^2}{2\alpha}
    \right),
    \quad \theta'_i \in \Theta_i.
\end{equation}
This factorization enables efficient and parallelizable sampling across dimensions, while allowing discrete transitions to be guided by a smoother local geometry than would be accessible when centering proposals directly at the discrete state $\theta$.

Importantly, the use of a continuous intermediate to mediate discrete proposals is not restricted to the specific Langevin-like form in Equation~\ref{Eq:proposal}. The same principle can be applied to other gradient-based discrete samplers, such as Gibbs-with-Gradients (GWG)~\citep{grathwohl2021oops}, by replacing the underlying discrete proposal kernel with its continuous-intermediate counterpart. We discuss such extensions in the supplementary appendix.

\begin{algorithm}[t]
\caption{Discrete Langevin Samplers via Continuous Intermediates}
\label{alg1}
\begin{algorithmic}[1]
\REQUIRE Stepsizes $\alpha$, $\alpha_0$; Initial state $\theta_0$.
\FOR{$k = 0,1,2,\ldots$}
    \STATE \COMMENT{Continuous intermediate}
    \STATE Compute $\theta^{c,\text{raw}}_k \gets \theta_k + \frac{\alpha_0}{2}\nabla U(\theta_k)$.
    \STATE Set $\theta^c_k \gets \operatorname{Proj}_K(\theta^{c,\text{raw}}_k)$.

    \STATE \COMMENT{Discrete proposal}
    \FOR{$i = 1, 2, \ldots, d$}
        \STATE Construct $q_i(\cdot \mid \theta^c_k)$ as in Equation~\ref{coo}.
        \STATE Sample $\theta'_{k,i} \sim q_i(\cdot \mid \theta^c_k)$.
    \ENDFOR
    \STATE Set $\theta'_k = (\theta'_{k,1},\ldots,\theta'_{k,d})$.

    \STATE \COMMENT{Optional MH correction}
    \IF{with MH step}

    \STATE Compute $q(\theta'_k \mid \theta^c_k) = \prod_i q_i(\theta'_{k,i} \mid \theta^c_k)$.
    \STATE Compute $\theta^{c',\text{raw}}_k \gets \theta'_k + \frac{\alpha_0}{2}\nabla U(\theta'_k)$.
    \STATE Set $\theta^{c'}_k \gets \operatorname{Proj}_K(\theta^{c',\text{raw}}_k)$.
    \STATE Compute $q(\theta_k \mid \theta^{c'}_k) = \prod_i q_i(\theta_{k,i} \mid \theta^{c'}_k)$.

    \STATE Set $\theta_{k+1} \gets \theta'_k$ with probability in Equation~\ref{mh}.
    \ELSE
        \STATE Set $\theta_{k+1} \gets \theta'_k$.
    \ENDIF
\ENDFOR
\ENSURE Samples $\{\theta_k\}$.
\end{algorithmic}
\end{algorithm}

\subsection{Metropolis--Hastings Correction}
\label{sec:mh}
To ensure the resulting Markov chain has the desired stationary distribution $\pi(\theta)$, we optionally apply a Metropolis-Hastings (MH) correction~\citep{metropolis1953equation,hastings1970monte}, which is usually combined with proposals to make the Markov chain reversible. Given the proposal $\theta' \sim q(\cdot|\theta^c)$, the acceptance probability is
\begin{equation}
\label{mh}
    A(\theta \to \theta')
    =
    \min\!\left(
        1,
        \exp\!\big(U(\theta') - U(\theta)\big)
        \frac{
            q(\theta \mid \theta^{c'})
        }{
            q(\theta' \mid \theta^c)
        }
    \right),
\end{equation}
where $\theta^{c}$ and $\theta^{c'}$ denote the continuous intermediates associated with $\theta$ and $\theta'$, respectively. 

While the MH correction enforces detailed balance, we find empirically that cDLS often performs effectively even without this adjustment. This observation is consistent with prior work showing that non-reversible Markov chains can exhibit improved mixing behavior and reduced asymptotic variance in Markov chain Monte Carlo methods~\citep{diaconis2000analysis,duncan2016variance,ma2015complete}. Moreover, incorporating the MH correction offers a practical advantage by enabling adaptive stepsize selection based on the acceptance rate~\citep{NEURIPS2022_96c6f409}, whereas samplers without MH correction typically rely on heuristic rules or grid-based tuning to identify suitable parameters.

\subsection{Summary of the cDLS Framework}
The cDLS framework introduces a two-stage update mechanism for discrete sampling: a gradient-guided continuous intermediate followed by a discrete update induced by this intermediate. By temporarily lifting the dynamics into continuous space, cDLS enables gradient information to be exploited more effectively while preserving the discrete nature of the Markov chain.

When combined with MH correction, the resulting algorithm corresponds to the \textit{Discrete Metropolis-Adjusted Langevin Algorithm via Continuous Intermediates} (cDMALA); without MH correction, it yields the \textit{Discrete Unadjusted Langevin Algorithm via Continuous Intermediates} (cDULA). The complete procedures are summarized in Algorithm~\ref{alg1}.

\section{Theoretical Analysis} 
\label{theory}
In this section, we provide a theoretical analysis of the proposed cDLS
framework. Our analysis proceeds in two stages. We first study a simple
and widely used log-quadratic setting, which admits an exact
characterization and serves as a baseline for understanding the effect
of continuous intermediates. This characterization applies to the unprojected intermediate. We then analyze the Metropolis-adjusted variant cDMALA using its projected proposal and establish non-asymptotic convergence guarantees.

\subsection{A Simple and Widely Used Log-Quadratic Case}
\label{log-qua}
We begin with a simple yet widely used setting in which the target distribution $\pi(\theta)$ admits a log-quadratic form,
\begin{equation}
    \label{Eq:log-qua}
    \pi(\theta)\propto \exp(\theta^\top W\theta + b^\top\theta),
    \quad \theta \in \Theta,
\end{equation}
where $W \in \mathbb{R}^{d\times d}$ is symmetric (otherwise replaced by $(W + W^\top)/2$) and $b \in \mathbb{R}^d$. Such distributions arise naturally in structured discrete models, including Ising models and other pairwise graphical models~\citep{mezard2009information,wainwright2008graphical}. In this setting, we establish reversibility of the cDULA chain and derive a bound on its stationary bias that makes the dependence on both stepsizes explicit.

\begin{theorem}
\label{rever}
Assume the target distribution $\pi$ is log-quadratic as in Equation~\ref{Eq:log-qua}. Let $\lambda_{\min}$ denote the smallest eigenvalue of $W$, and assume $\alpha > 0$, $\alpha_0 \ge 0$. Then:

\rmnum{1}\quad The Markov chain defined by the proposal $q(\cdot\mid\theta^c)$ in Equation~\ref{Eq:proposal} is reversible.

\rmnum{2}\quad If $\alpha_0 = o(\alpha)$ as $\alpha\to0$, the stationary distribution $\pi_{\alpha,\alpha_0}$ converges weakly to $\pi$. Moreover, for all sufficiently small $\alpha$,
\[
    \|\pi_{\alpha,\alpha_0}-\pi\|_1
    \le C\left[
        \frac{\alpha_0}{\alpha}
        +\exp\!\left(
            -\frac{1}{2\alpha}
            -\frac{(\alpha+\alpha_0)\lambda_{\min}}{2\alpha}
        \right)
    \right],
\]
where $C>0$ depends only on fixed model $(\Theta,W,b)$ and is independent of $\alpha$ and $\alpha_0$.
\end{theorem}

Theorem~\ref{rever} implies asymptotic correctness for unprojected
cDULA as $\alpha\to0$ when $\alpha_0=o(\alpha)$. For fixed $\alpha$
and $\lambda_{\min}>0$, the exponential term in the bound is smaller
than its DULA counterpart ($\alpha_0=0$) by a factor of
$\exp(-\alpha_0\lambda_{\min}/(2\alpha))$. At the same time, the
continuous intermediate introduces an additional term of order
$\alpha_0/\alpha$ in the bound.

In practice, cDULA can achieve lower sampling error than DULA over
a finite number of iterations at moderate stepsizes, as observed
in the Ising model experiments.

\subsection{Non-asymptotic Convergence}
\label{non-asy}
Beyond asymptotic bias, we now analyze the non-asymptotic behavior of cDMALA. Our goal is to provide theoretical guarantees for the convergence rate and support statistical inference from finite samples. We establish these results by proving uniform ergodicity of the Markov chain $P$ under standard smoothness assumptions, which are common in the literature on optimization and sampling~\citep{logcave2017,opti2018}. We begin with the smoothness assumption used to derive the minorization bound.
\begin{assumption}
\label{l-lip}
The energy function $U \in \mathcal{C}^2(\mathbb{R}^d)$ has an
$L$-Lipschitz gradient, i.e.,
\[
    \|\nabla U(\theta)-\nabla U(\theta')\|_2
    \le L\|\theta-\theta'\|_2,
    \qquad \forall\,\theta,\theta'\in\mathbb{R}^d.
\]
\end{assumption}
We assume that the projection set $K$ is closed and convex and
contains $\Theta$. The nonexpansiveness of the projection controls
how far the intermediate moves from the current state. The
Lipschitz condition then controls the change in the gradient over
that displacement. These bounds give an explicit minorization
constant for $P$.

\begin{lemma}
\label{non-lemma}
Let Assumption~\ref{l-lip} hold. Then the Markov kernel $P$ associated with \textsc{cDMALA} satisfies
\[
    p(\theta\mid\theta')
    \ge \epsilon_{\alpha,\alpha_0}
    \frac{\exp(U(\theta))}
         {\sum_{\vartheta\in\Theta}\exp(U(\vartheta))},
    \qquad \forall\,\theta,\theta'\in\Theta.
\]

where
\[
    \epsilon_{\alpha,\alpha_0}
    =\exp\!\left[
        -\frac{D^2}{2\alpha}
        -\left(
            \frac{3}{2}+\frac{\alpha_0}{2\alpha}
            +\frac{L\alpha_0}{4}
        \right)DG
    \right],
\]
with $D=\max_{\theta,\theta'\in\Theta}\|\theta-\theta'\|_2$ and $G=\min_{\theta\in\Theta}\|\nabla U(\theta)\|_2+LD$.
\end{lemma}
The minorization condition in Lemma~\ref{non-lemma} implies uniform ergodicity of the Markov chain and yields the following non-asymptotic convergence guarantees.

\begin{theorem}
\label{infer}
Under Assumptions~\ref{l-lip}, the Markov chain $P$ induced by \textsc{cDMALA} satisfies:

\rmnum{1}\quad \textbf{Uniform ergodicity.}
For every $n\ge1$,
\[
    \sup_{\theta\in\Theta}
    \|P^n(\theta,\cdot)-\pi\|_{\mathrm{TV}}
    \le (1-\epsilon_{\alpha,\alpha_0})^n.
\]
\rmnum{2}\quad \textbf{Central Limit Theorem.}
For any real-valued test function $f$,
\[
\sqrt{n}\!\left(
\frac{1}{n} \sum_{i=1}^n f(X_i) - \mathbb{E}_{\pi}[f]
\right)
\xrightarrow{d} \mathcal{N}(0, \sigma_*^2),
\]
for some $\sigma_*^2 \ge 0$.
\end{theorem}

Theorem~\ref{infer} shows that \textsc{cDMALA} converges geometrically in total variation and asymptotic normality for sample averages. Setting $\alpha_0=0$ recovers the corresponding convergence bound for \textsc{DMALA}. For fixed $\alpha$, the continuous intermediate multiplies the minorization constant $\epsilon_{\alpha,0}$ by
$\exp[-\alpha_0(1/(2\alpha)+L/4)DG]$. This factor reflects the cost of bounding the displacement and gradient variation uniformly
over the state space.

\section{Experiments}
\label{exp}
For both sampling and learning tasks, we compare our method against a range of representative discrete samplers, including Gibbs sampling, Gibbs-with-Gradients
(GWG)~\citep{grathwohl2021oops}, the Discrete Unadjusted Langevin Algorithm (DULA), the Discrete Metropolis-Adjusted Langevin Algorithm (DMALA)~\citep{zhang22_dlp}, and Automatic Cyclical Scheduling~\citep{pynadath_gradient-based_2024}. These methods cover both classical and recent gradient-based approaches for sampling from discrete distributions. All methods are implemented in \texttt{Pytorch}, and we use the official release of code from previous papers when possible. To ensure a fair comparison, hyperparameters for all methods are tuned according to the guidelines suggested in the original works. Additional implementation details and hyperparameter settings are provided in the supplementary appendix.

\subsection{Sampling From Ising Models}
\label{Ising}
We consider a $5 \times 5$ lattice Ising model with $\theta \in \{-1, 1\}^{25}$ and energy $U(\theta)=a\theta^\top W\theta+b\theta$, where $W$ is the lattice adjacency matrix, $a$ controls interaction strength, and $b$ is the external bias.

\begin{figure*}[t]
\begin{center}
\centerline{
\begin{tabular}{@{}cccc@{}}
\includegraphics[width=0.235\textwidth]{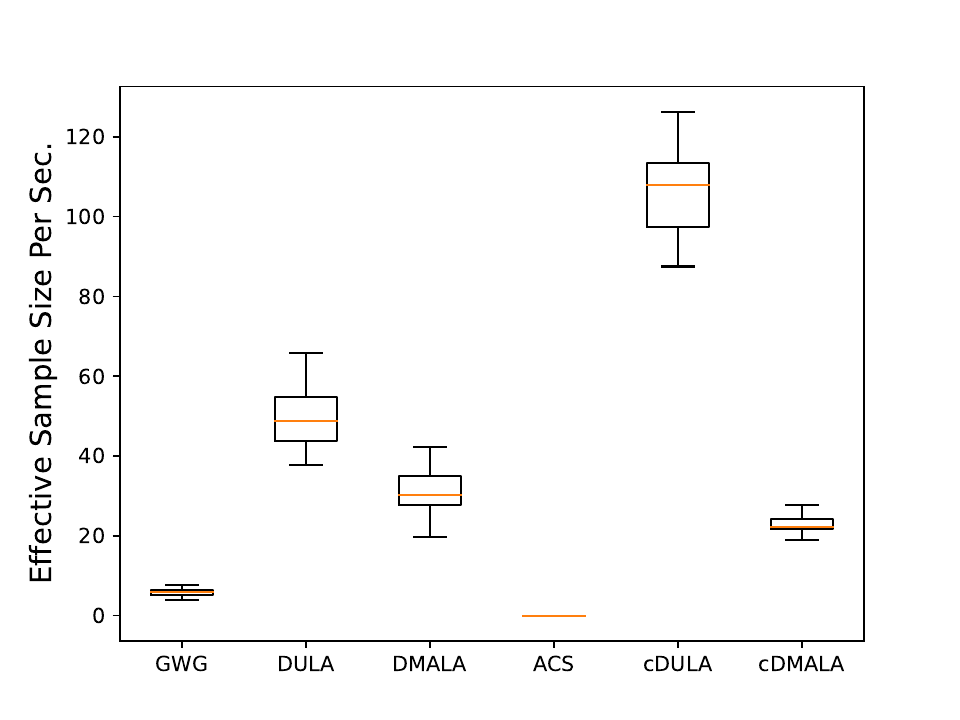}&
\includegraphics[width=0.235\textwidth]{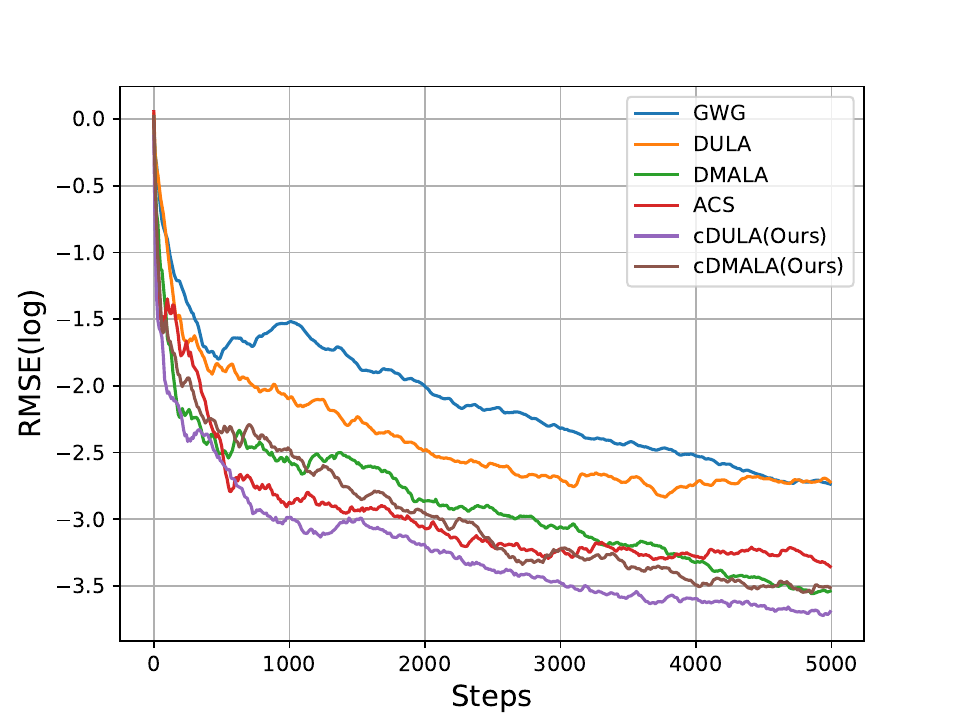}&
\includegraphics[width=0.235\textwidth]{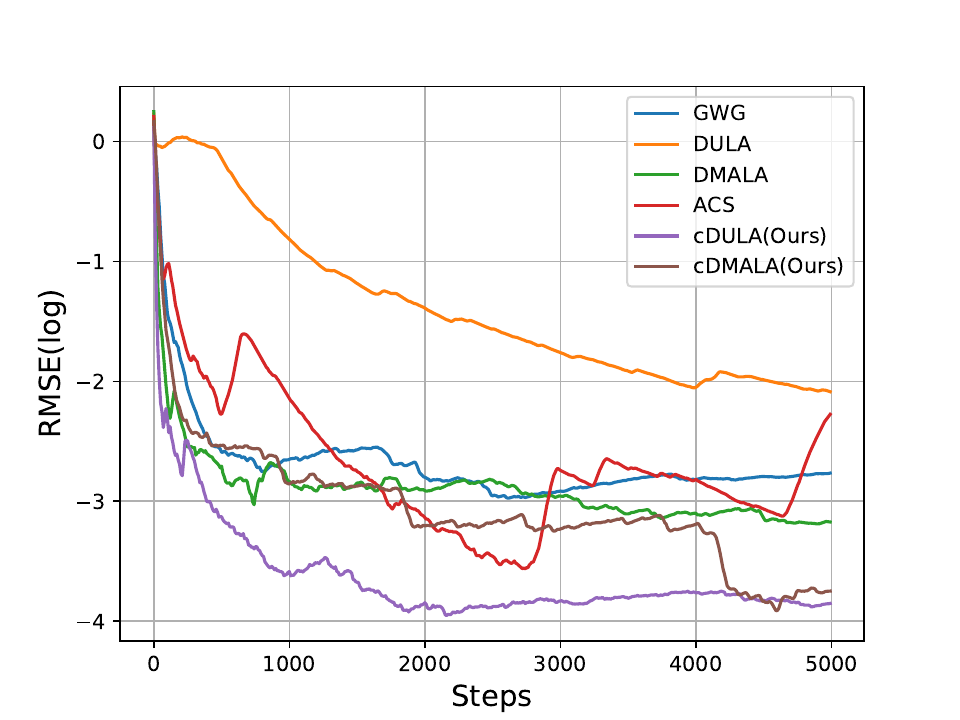}&
\includegraphics[width=0.235\textwidth]{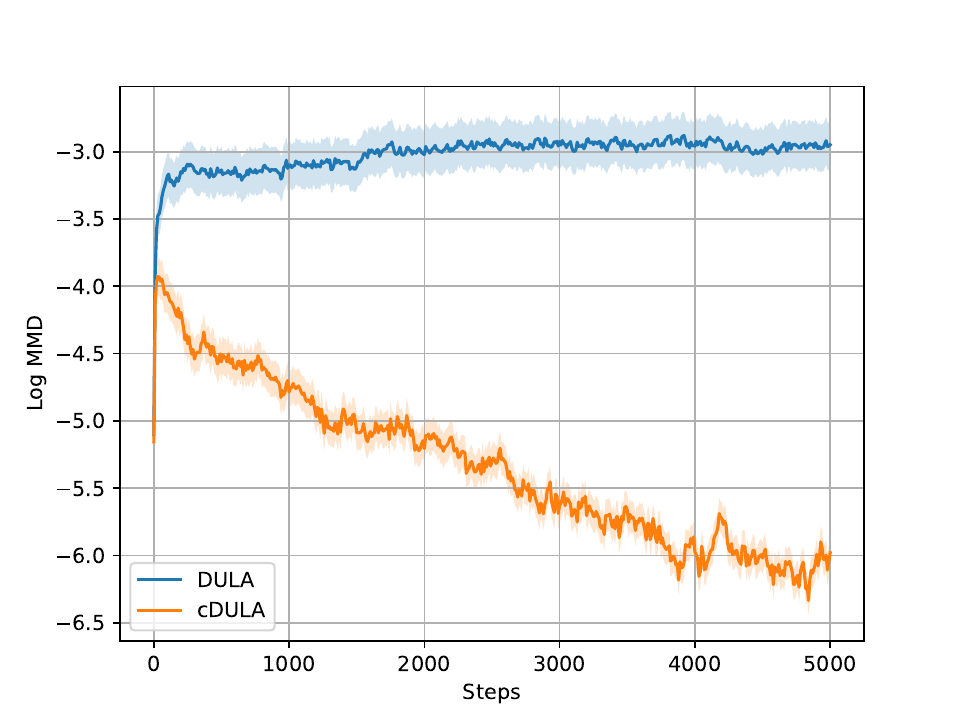}
\\
(a) ESS& (b) $a = 0.1,b = 0.2$&(c) $a = 0.2,b = 0.1$ & (d) Set $\alpha=0.2$

\end{tabular}
}
\caption{Ising model sampling results. (a) cDULA yields the largest effective sample size (ESS) per second and (b)\&(c) achieves the lowest or competitive RMSE error among all the methods compared. (d) Stability comparison under a larger stepsize $\alpha=0.2$, where DULA becomes unstable while cDULA remains well-behaved. }
\label{fig:ising-sampling}
\end{center}
\end{figure*}

\paragraph{Results}
Figure~\ref{fig:ising-sampling} reports the sampling performance on the $5\times5$ Ising model. As shown in Figure~\ref{fig:ising-sampling}(a), cDULA achieves the largest
effective sample size (ESS)~\citep{ess2001} per second among all compared methods, indicating substantially reduced sample autocorrelation and more effective exploration of the discrete state space.

We further assess finite-sample accuracy by measuring the root-mean-square error (RMSE) between the empirical mean and the true mean. Figure~\ref{fig:ising-sampling}(b) shows that cDULA converges faster and attains the lowest or comparable RMSE across methods. This suggests that incorporating continuous intermediates enables more informed discrete updates, allowing the chain to reach high-probability regions more efficiently under a fixed computational budget. Figures~\ref{fig:ising-sampling}(c) demonstrate that this advantage persists across different interaction strengths and external fields, indicating robustness to changes in model geometry.

To further investigate stability with respect to stepsize selection, we compare DULA and cDULA under different values of $\alpha$ in Figure~\ref{fig:ising-sampling} and the supplementary appendix. When $\alpha = 0.2$, DULA exhibits clear instability and divergence, whereas cDULA remains stable and continues to explore the target distribution effectively. Even when both methods use a smaller stepsize $\alpha = 0.1$, cDULA consistently outperforms DULA, highlighting the benefit of gradient-guided continuous exploration beyond mere stepsize tuning. When parameters are jointly fine-tuned, the performance gap becomes even more pronounced.

Notably, cDULA achieves strong empirical performance even without MH correction. We attribute this to the proposal distribution induced by continuous intermediates, which better exploits local geometric structure than purely discrete proposals. Nevertheless, in more challenging learning scenarios that may exhibit divergence (e.g., the Learning Energy-based Models), incorporating MH correction provides a principled guarantee of convergence, as we have demonstrated in Theorem 2.

\subsection{Sampling From Restricted Boltzmann Machines}
\label{RBMs}
Building on the Ising model experiments, we further evaluate cDLS on a more expressive structured distribution: the Restricted Boltzmann Machine (RBM). RBMs are generative energy-based models that define an unnormalized probability distribution over binary visible variables, with energy function
\begin{equation}
    U(\theta)
    =
    \sum_i \mathrm{Softplus}(W\theta + a)_i
    + b^\top \theta,
\end{equation}
where $\{W, a, b\}$ denote the model parameters and $\theta \in \{0,1\}^d$ represents the visible units.

Compared to Ising models, RBMs induce more complex, non-quadratic energy landscapes through latent-variable interactions, posing a more challenging sampling task. Following prior work~\citep{grathwohl2021oops, zhang22_dlp}, all samplers are initialized randomly. The RBM parameters $\{W, a, b\}$ are trained using contrastive divergence~\citep{hinton2002training}. Sampling quality is evaluated using the Maximum Mean Discrepancy (MMD) between samples generated by each method and reference samples obtained via Block-Gibbs sampling, which exploits the conditional independence structure of RBMs.

\begin{figure*}[ht]
\begin{center}
\centerline{
\begin{tabular}{ccc}
\includegraphics[width=0.3\textwidth]{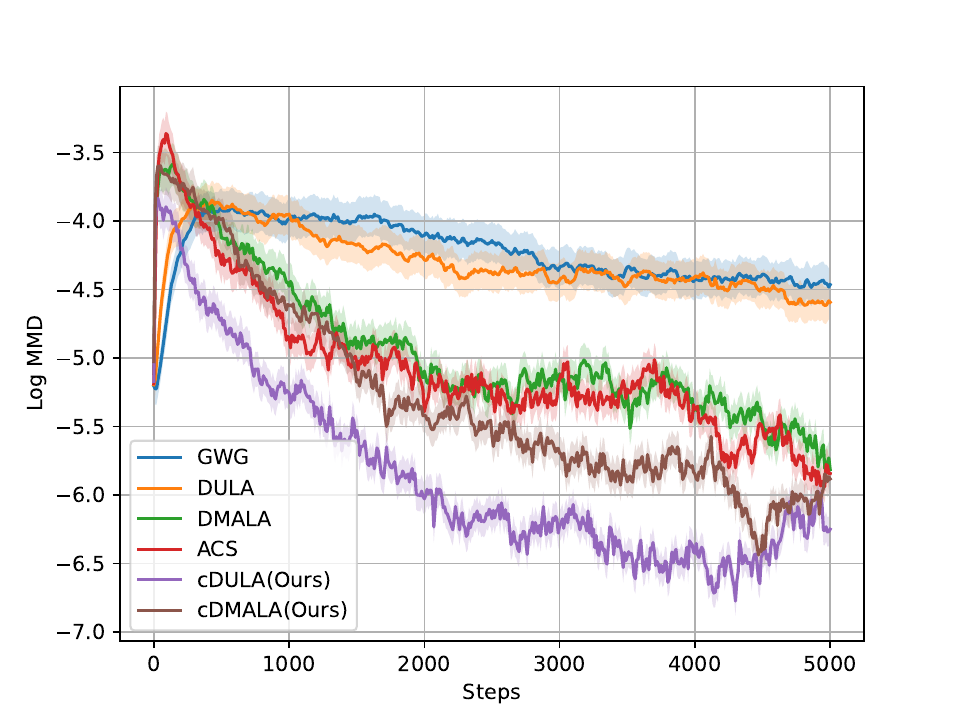}&
\includegraphics[width=0.3\textwidth]{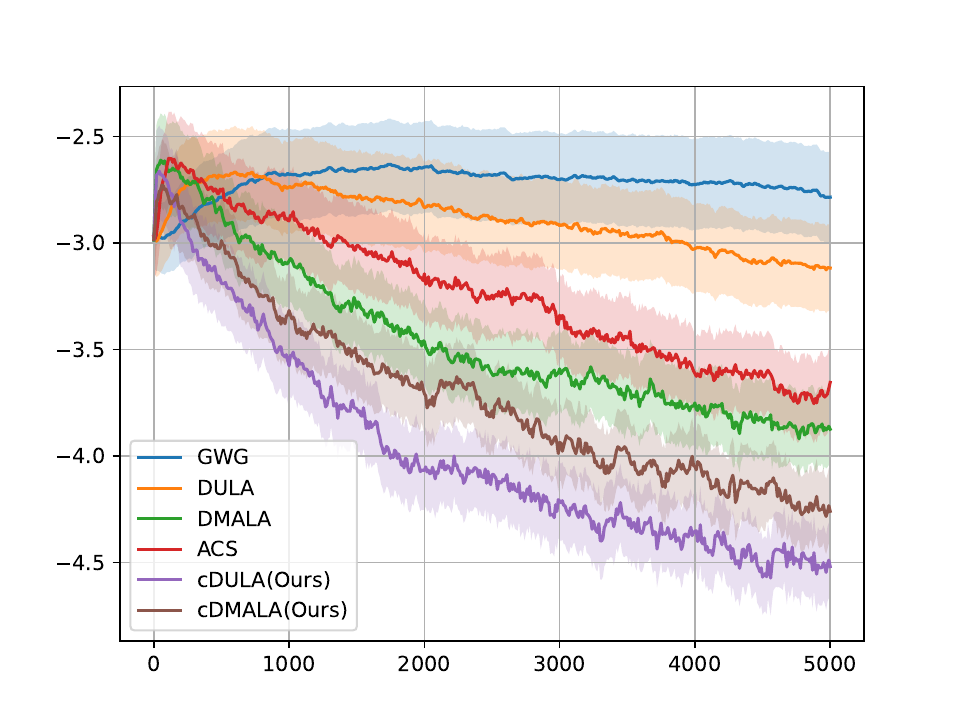}&
\includegraphics[width=0.3\textwidth]{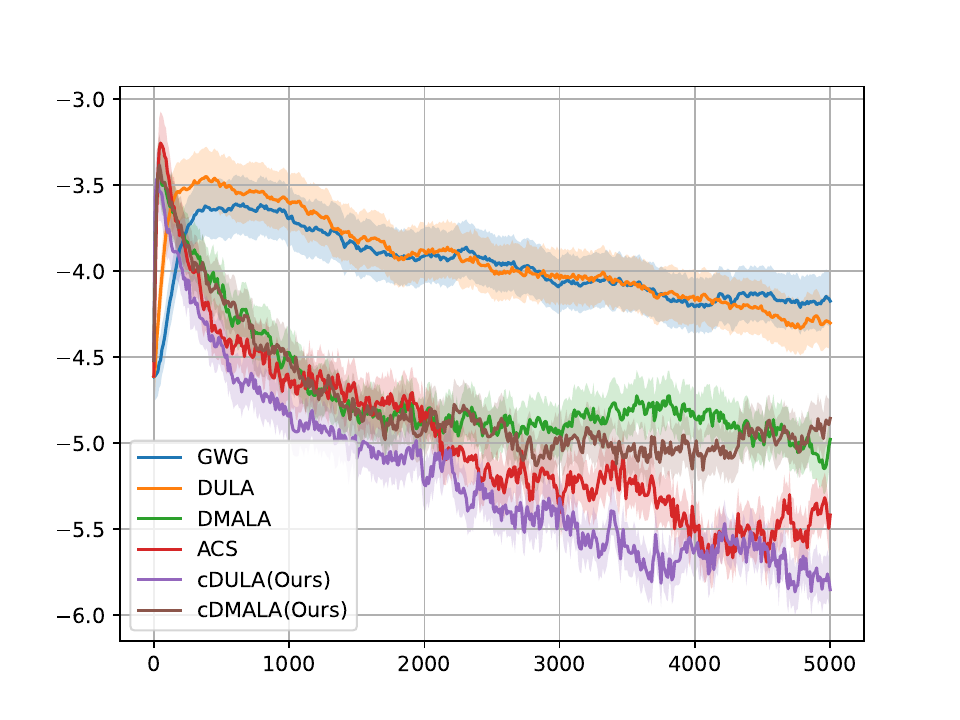}
\\
(a) MNIST & (b) KMNIST & (c) EMNIST \\
\includegraphics[width=0.3\textwidth]{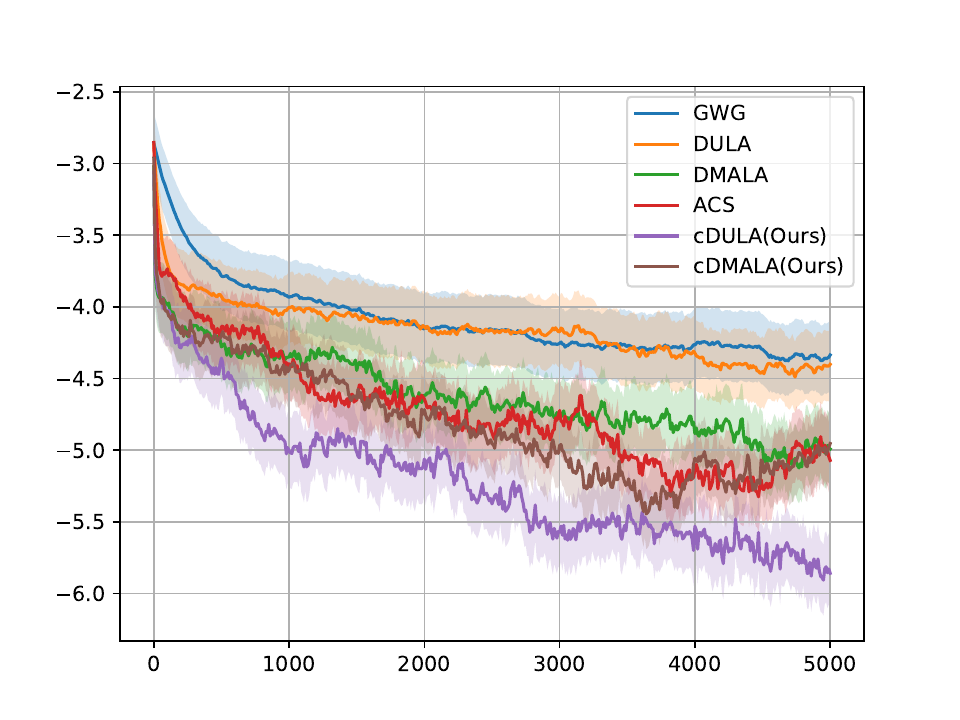}&
\includegraphics[width=0.3\textwidth]{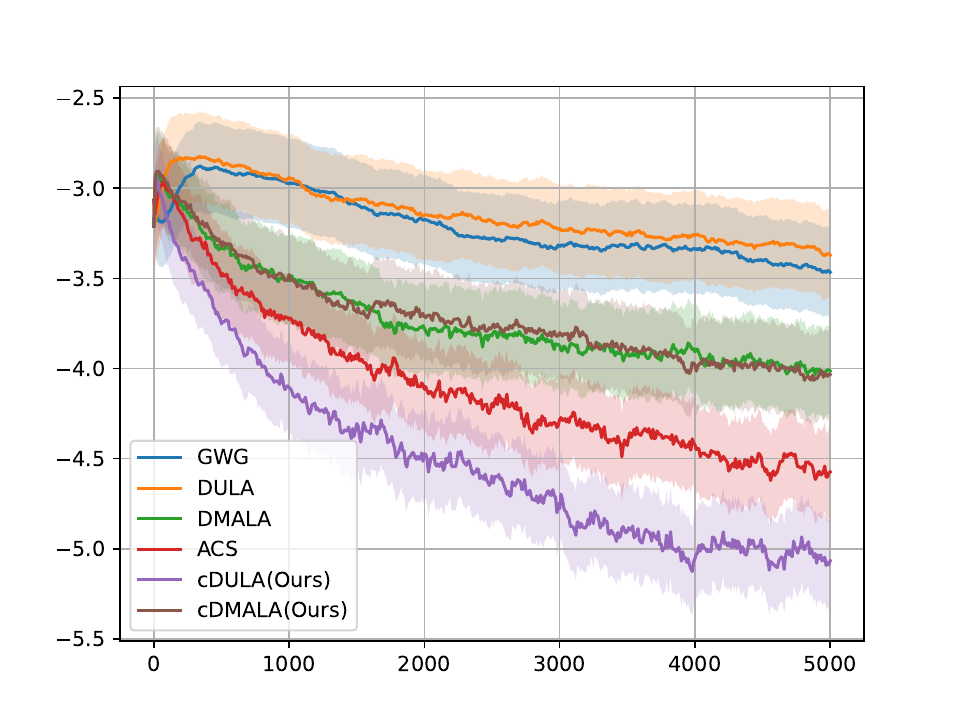}&
\includegraphics[width=0.3\textwidth]{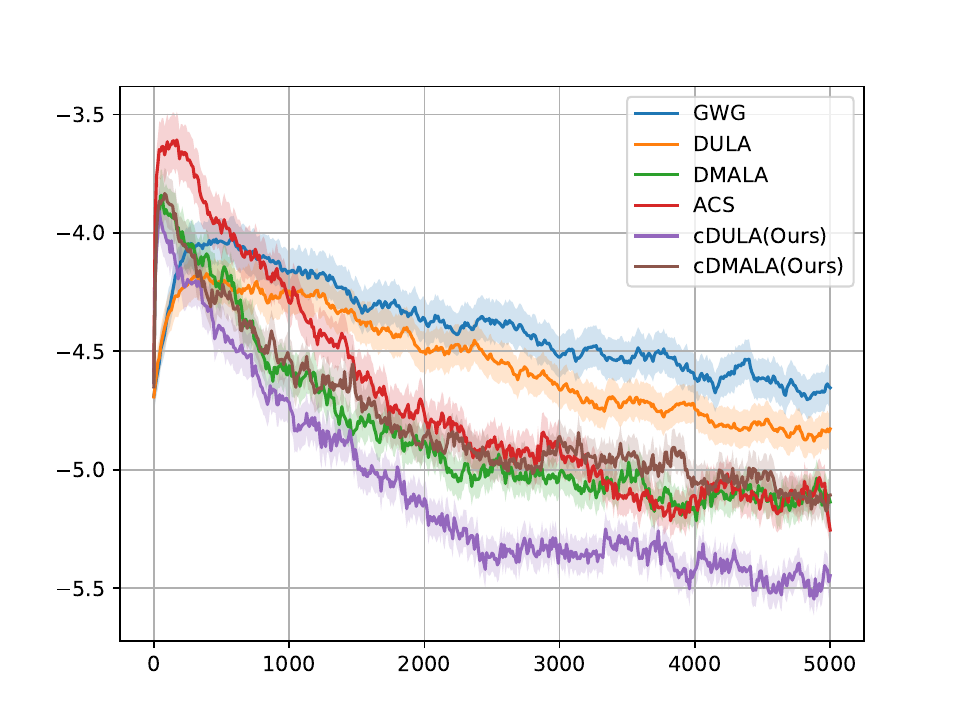}
\\
(d) Fashion & (e) Caltech & (f) Omniglot
\end{tabular}
}
\caption{
RBM sampling results measured by MMD to Block-Gibbs reference samples.
cDLS, particularly cDULA, achieves competitive or superior convergence across all datasets.
}
\label{fig:rbm-sampling}
\end{center}
\end{figure*}

\paragraph{Results}
Figure~\ref{fig:rbm-sampling} reports the MMD convergence curves across six benchmark datasets. cDLS, and in particular cDULA, consistently attains lower MMD values or faster convergence compared to baseline discrete samplers. The improvements are especially pronounced on datasets with more complex or multimodal structure, such as MNIST-like datasets, Caltech, and Omniglot.

These results indicate that incorporating continuous intermediates enables more effective exploration of the non-quadratic energy landscapes induced by RBMs, leading to improved finite-sample performance. Additional qualitative results, including generated samples and runtime comparisons, are provided in the supplementary appendix.

\subsection{Learning Energy-based Models}
\label{ebm_learn}
We further evaluate our methods on deep convolutional energy-based models (EBMs) to demonstrate their efficiency in large-scale settings. In these experiments, the energy function $E_{\theta}$ is parameterized by a ResNet~\citep{he2016deep}, trained using Persistent Contrastive Divergence (PCD)~\citep{tieleman2008training,tieleman2009using} with a replay buffer~\citep{du2019implicit}, following the setups of \citet{grathwohl2021oops} and \citet{zhang22_dlp}. After training, we employ Annealed Importance Sampling (AIS) to estimate the model likelihood. Guided by the findings of \citet{pynadath_gradient-based_2024}, we use 10 sampling steps per training iteration for all datasets, except for Caltech, where we adopt 30 steps to ensure sufficient mixing. 

%\paragraph{Experiment Design}
%We use the same EBM model architecture as \citet{grathwohl2021oops,zhang22_dlp} and follow the same experimental design, where we implement ResNet with 8 residual blocks of 64 feature maps. We evaluate the models every 5,000 iterations by running AIS for 10, 000 steps. The reported results are from the model that performs the best on the validation set. The final reported numbers are generated by running 300, 000 iterations of AIS. All the models are trained with Adam with a learning rate of 0.0001 for 50, 000 iterations. We show the generated images with cDULA and cDMALA in the supplementary appendix.

\paragraph{Results}
Table~\ref{T:ebm_learn} demonstrates that our method achieves superior performance over GWG and DLP. This advantage comes from our sampler’s enhanced capacity to explore a broader range of modes per iteration, which accelerates the discovery of high probability regions. Such efficient exploration directly translates into higher-quality gradient estimates during training, driving more stable and effective model updates. It is reasonable to hypothesize that cDLS with multi-step or adaptive exploration steps will be more advantageous in such complex experiments~\citep{loshchilov2017sgdr,zhang2019cyclical,pynadath_gradient-based_2024}.

Additional experiments on learning energy-based models, including Ising models, Restricted Boltzmann Machines, and Bayesian neural networks, are presented in the supplementary appendix. To better understand the source of the empirical gains observed in the previous sections, we next conduct a comparison of algorithmic variants.

%\begin{table*}[t]
%\caption{Log likelihood scores for EBM learning on test data as estimated by AIS. cDLS is able to achieve better results than the baselines. Previous results are mainly taken from \citet{pynadath_gradient-based_2024}.}
%\label{T:ebm_learn}
%\begin{center}
% \resizebox{\textwidth}{!}{
%		\begin{tabular}{@{}l|ccccc|cc@{}}
  %               \toprule
		% Dataset	            & Gibbs   &  GWG    &DULA    & DMALA  & ACS & cDULA   &cDMALA     \\ \midrule
		% MNIST	            & -117.17 &  -80.01 & -81.20 & -79.93 & -79.76 & -80.42  & \textbf{-79.55}	\\
  %       Dynamic MNIST       & -121.19 &  -80.51 & -80.06 & -80.13 & -79.70 & \textbf{-79.50}  & -79.62 	\\
		% Omniglot            & -142.06 &  -94.72 & -127.68& -100.08& -91.32 & -111.72 & \textbf{-91.01}    \\  
		% Caltech Silhouettes	& -163.50 &  -96.20 & -114.82& -99.35 & -88.34 & -102.56 & \textbf{-87.82}	\\
  %       \bottomrule 
%		\end{tabular}
        % }
%\end{center}
%\end{table*}
\begin{table}[t]
\caption{Log likelihood scores for EBM learning on test data as estimated by AIS. Full results including Gibbs and GWG are provided in the appendix.}
\label{T:ebm_learn}
\begin{center}
\setlength{\tabcolsep}{3pt}
\scriptsize
\begin{tabular}{@{}lccccc@{}}
\toprule
Dataset & DULA & DMALA & ACS & cDULA & cDMALA \\
\midrule
MNIST 
& -81.20 & -79.93 & -79.76 & -80.42 & \textbf{-79.55} \\
Dynamic MNIST 
& -80.06 & -80.13 & -79.70 & \textbf{-79.50} & -79.62 \\
Omniglot 
& -127.68 & -100.08 & -91.32 & -111.72 & \textbf{-91.01} \\
Caltech Sil. 
& -114.82 & -99.35 & -88.34 & -102.56 & \textbf{-87.82} \\
\bottomrule
\end{tabular}
\end{center}
\end{table}

\subsection{Comparison of Variants}
The primary advantage of cDULA over DULA comes from the continuous intermediates, which allow for maintaining the comparable error with a larger stepsize (under certain conditions, larger stepsizes can increase discretization error), shown in the supplementary appendix. cDULA achieves a significant performance gain, remaining stable even with a doubled stepsize (i.e., 0.1 $\to$ 0.2), whereas DULA diverges quickly under the same stepsize.

When comparing cDULA and cDMALA, we observe that cDULA performs better in most of our experiments (Figure~\ref{fig:rbm-sampling} and additional results in the supplementary appendix). This observation is consistent with prior work showing that non-reversible Markov chains can exhibit improved mixing behavior~\citep{diaconis2000analysis,duncan2016variance,ma2015complete}. For training complex EBMs, however, this adventure action of cDULA can lead to divergence on challenging datasets (e.g., Caltech in Table~\ref{T:ebm_learn}), while cDMALA remains stable and converges more reliably. We present this trade-off between efficiency and robustness without extensive hyperparameter tuning to emphasize the inherent characteristics of cDULA and cDMALA. 

The difference between cDMALA and DMALA entirely arises from the introduction of the continuous intermediates. Although MH correction in cDMALA occasionally leads to conservative updates, it still converges faster and yields larger effective sample sizes across several experiments (Figure~\ref{fig:rbm-sampling} and additional results in the supplementary appendix).

\section{Conclusions }
In our paper, we propose a hybrid discrete-continuous sampler for discrete spaces that extends gradient-based updates from purely discrete settings into an augmented continuous domain. By allowing samples to explore along gradient directions in this expanded space, our method improves the efficiency of sampling from high-dimensional discrete distributions. For different usage scenarios, we develop several corresponding variants, which include the unadjusted and Metropolis-Hastings adjusted versions. We prove the asymptotic convergence of our sampler under log-quadratic distributions and non-asymptotic bounds for the MH-adjusted version. Numerous experiments on many different tasks show that our method outperforms the baseline methods. As a simple and easy-to-use method, we hope that our method will improve the sampling efficiency of discrete distributions and provide a new perspective on the utilization of gradient information.

\section*{Acknowledgments}
We thank the anonymous reviewers for their careful reading and constructive feedback, which helped improve the theoretical analysis and presentation of this work. This research is supported in part by NSF IIS-2508145 and Amazon Research Award.
\bibliography{reference}
\ifextended
\onecolumn
\appendix

\setcounter{secnumdepth}{2}
\renewcommand{\thesection}{\Alph{section}}
\renewcommand{\thesubsection}{\thesection.\arabic{subsection}}

\makeatletter
\def\section{\@startsection{section}{1}{\z@}%
  {-2.5ex \@plus -1ex \@minus -.2ex}%
  {1.3ex \@plus .2ex}%
  {\normalfont\Large\bfseries}}
\makeatother

\section{Algorithm with Binary Variables}
cDLS could be simplified when the variable domain is binary $\Theta = \{0,1\}^d$. We obtain Algorithm \ref{alg2} from \ref{alg1} to help understand.
For compactness, define
\begin{align}
s_1(z,y) &= \frac{1}{2}\nabla U(y)\odot(1-z-y)-\frac{(1-z-y)^2}{2\alpha}, \\
s_0(z,y) &= \frac{1}{2}\nabla U(y)\odot(z-y)-\frac{(z-y)^2}{2\alpha}, \\
P(z|y) &= \frac{\exp(s_1(z,y))}{\exp(s_1(z,y))+\exp(s_0(z,y))}.
\label{eq:binary-prob}
\end{align}

\begin{algorithm}[ht]
\caption{Discrete Langevin Samplers via Continuous Intermediates for Binary Variables}
\label{alg2}
\begin{algorithmic}[1]
\REQUIRE The stepsize $\alpha,\alpha^0$.
\WHILE{True}
    \STATE Compute $\theta^c_{raw} = \theta + \frac{\alpha_0}{2}\nabla U(\theta)$.
    \STATE Project $\theta^c_{raw}$.
    \STATE Compute $P(\theta|\theta^c)$ using Equation~\ref{eq:binary-prob}.
    \STATE Sample $\mu\sim \text{Unif}(0,1)^d$.
    \STATE $I \leftarrow \textbf{dim}(\mu \le P(\theta|\theta^c))$.
    \STATE $\theta' \leftarrow \textbf{flipdim}(I)$.

    \IF{With MH Correction}
    \STATE Compute
    $q(\theta'\mid\theta)
    = \prod_{i\in I}P_i(\theta\mid\theta^c)
      \prod_{i\notin I}(1-P_i(\theta\mid\theta^c))$.

    \STATE Compute
    $\theta_{\mathrm{raw}}^{c'}
    = \theta' + \frac{\alpha_0}{2}\nabla U(\theta')$.

    \STATE Set
    $\theta^{c'}=\operatorname{Proj}_K
    (\theta_{\mathrm{raw}}^{c'})$.

    \STATE Compute the coordinate-wise flip probabilities
    $P(\theta'\mid\theta^{c'})$ using the proposal in
    Equation~\ref{Eq:proposal}.

    \STATE Compute
    $q(\theta\mid\theta')
    = \prod_{i\in I}P_i(\theta'\mid\theta^{c'})
      \prod_{i\notin I}(1-P_i(\theta'\mid\theta^{c'}))$.

    \STATE Set $\theta\leftarrow\theta'$ with the acceptance
    probability in Equation~\ref{mh}; otherwise, retain $\theta$.
\ELSE
    \STATE $\theta\leftarrow\theta'$.
\ENDIF
\ENDWHILE
\ENSURE \textbf{samples}$\{\theta_k\}$.
\end{algorithmic}
\end{algorithm}

\section{Algorithm with Categorical Variables}
When using one-hot vectors to represent categorical variables, our algorithm becomes 
\begin{equation*}
     \text{Categorical}\left(\text{Softmax}\left(\frac{1}{2}\nabla U(\theta^c)_i^\top(\theta_i^{'}-\theta_i^c) - \frac{\|\theta'_i - \theta_i^c\|_2^2}{2\alpha}\right)\right).
\end{equation*}
where $\theta_i^{'}$ is the one-hot vector, $\theta_c^{'}$ is the explored vector. Notably, if one-hot vectors are used, the gradient-explored vectors should extend on the coordinate with one. That is say, Equation \ref{Eq:map} for $\theta = e_i$ should follow that 
\begin{equation*}
    \theta^{c} = \text{argmin}_{y\in K}||y - \theta{c}|| = Proj_{K}(\theta^{c}_{raw})
\end{equation*}
Actually, if the variables are ordinal with clear ordering information, we can also use integer representation $\theta\in \{0,1\cdots, K-1\}^d$ and follow Equation~\ref{Eq:extend}, Equation~\ref{Eq:map} and Equation~\ref{Eq:proposal} to sample from discrete distributions.

\section{Necessity of the Projection}
One direct method is without Equation \ref{Eq:map}. That is, the sample has explored its domain by gradient, then updates according to the extended continuous sample. However, it may meet some obstacles and be beyond the sample domain, which will result in a very low acceptance probability in practice. For example, in the RBM experiment, its acceptance probability is 0.001\% while cDMALA’s acceptance probability is 62\% on average. We use a simple illustration in Figure~\ref{visualize}.

\section{Accelerating Other Gradient-Based Samplers via Continuous Intermediates}
\label{other_method}
In the main text, we primarily focus on discrete Langevin samplers. In this section, we extend our framework to demonstrate how continuous intermediates can also accelerate other gradient-based discrete samplers.

Recall that in \citet{grathwohl2021oops}, Gibbs with Gradients (GWG) updates samples through several coordinate-wise steps. For simplicity, we consider the case of binary variables. 

\begin{algorithm}[ht]
\caption{Gibbs With Gradients for Binary Variables}
\label{alg3}
\begin{algorithmic}[1]
\REQUIRE energy function $U(\cdot)$, current sample $\theta$.
\WHILE{True}
    \STATE Compute $\tilde{d}(\theta) = -(2\theta-1)\odot\nabla U(\theta)$.
    \STATE Compute $q(i|\theta) = \text{Categorical}\left(\text{Softmax}\left(\frac{\tilde{d}(\theta)}{2}\right)\right)$.
    \STATE Sample $i\sim q(i|\theta)$.
    \STATE $\theta' = \texttt{flipdim}(\theta,i)$.
    \STATE Compute $q(i|\theta') = \text{Categorical}\left(\text{Softmax}\left(\frac{\tilde{d}(\theta')}{2}\right)\right)$.
    \STATE Accept with probability:
    \STATE $\min\left(\exp(U(\theta') - U(\theta))\frac{q(i|\theta')}{q(i|\theta)},1\right)$.
\ENDWHILE
\ENSURE \textbf{samples}$\{\theta_k\}$.
\end{algorithmic}
\end{algorithm}
When computing $\tilde{d}(\theta)$, introducing a continuous intermediate enables the sampler to construct a more informed proposal. Specifically, we replace this step with
\begin{equation}
\label{Eq:gwg}
    \theta^{c} = \text{Proj}_{K}(\theta + \frac{\alpha_0}{2}\nabla U(\theta)) = \arg\min_{y\in K} \| y - \theta - \frac{\alpha_0}{2}\nabla U(\theta) \|.
\end{equation}

We refer to this variant as Gibbs with Gradients via Continuous intermediates (cGWG) and simply evaluate it on Restricted Boltzmann Machines (RBMs). Although cGWG updates only a single coordinate at each step, similar to the original GWG, it achieves consistently better performance, highlighting the effectiveness of incorporating continuous intermediates.

\begin{figure}[ht]
\begin{center}
\centerline{
\begin{tabular}{ccc}
\includegraphics[width=0.35\columnwidth]{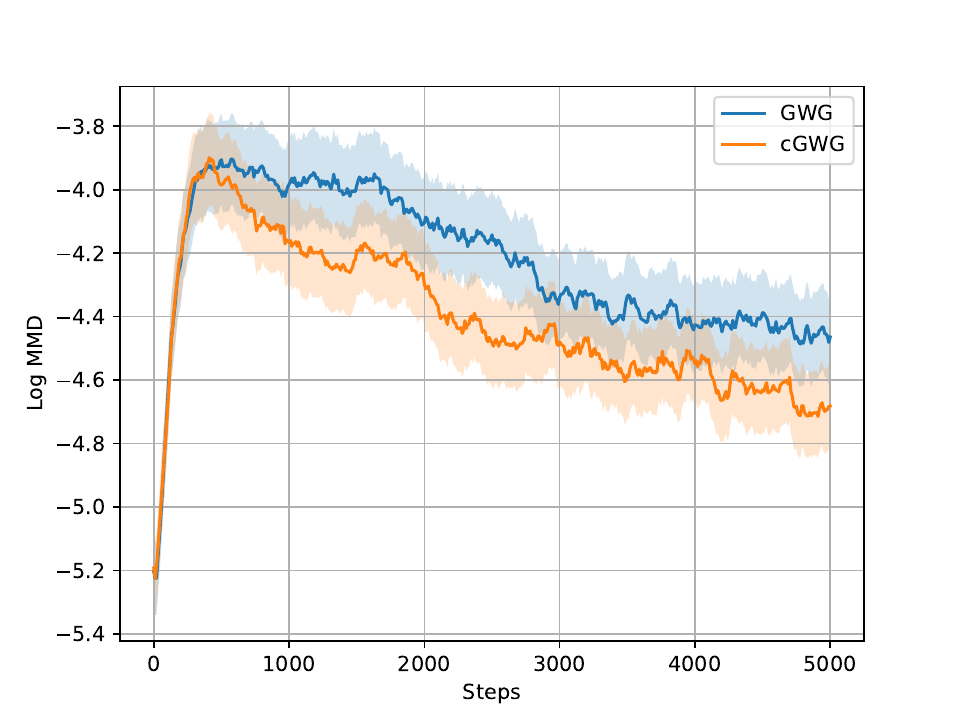}&
\includegraphics[width=0.34\columnwidth]{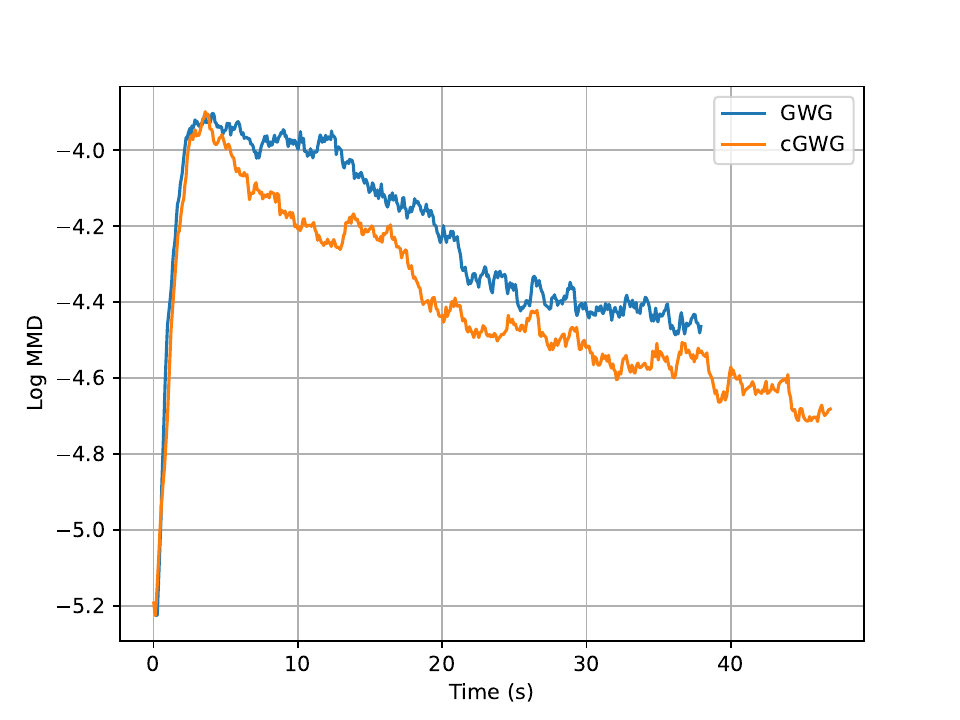}

\\
(a) Log-MMD vs. Step & (b) Log-MMD vs. Time \\
\end{tabular}
}
\caption{RBM Sampling for GWG and cGWG.}
\label{fig:cgwg}
\end{center}
\end{figure}

\section{Proof of Theorem~\ref{rever}}
\textit{Proof.}
Throughout this proof, we use the quadratic energy $U(z)=z^\top Wz+b^\top z$ on $\mathbb{R}^d$, with $W=W^\top$, and the unprojected continuous intermediate. Recall that $\Theta$ is finite and $\|x-\theta\|_2\ge1$ for distinct $x,\theta\in\Theta$. Write $g(\theta)=\nabla U(\theta)=2W\theta+b$. Then
\[
    \theta^c=\theta+\frac{\alpha_0}{2}g(\theta),
    \qquad
    g(\theta^c)=g(\theta)+\alpha_0Wg(\theta).
\]
The transition probabilities are
\[
    q_{\alpha,\alpha_0}(x\mid\theta)
    =\frac{\exp(\ell_\theta(x))}
    {\sum_{y\in\Theta}\exp(\ell_\theta(y))},
\]
where
\[
    \ell_\theta(x)
    =\frac12 g(\theta^c)^\top(x-\theta^c)
      -\frac{\|x-\theta^c\|_2^2}{2\alpha}.
\]
Here $q_{\alpha,\alpha_0}(x\mid\theta)$ denotes the proposal $q(x\mid\theta^c)$ expressed as a transition from $\theta$.

\paragraph{Reversibility.}
Let $\widetilde\alpha=(\alpha+\alpha_0)/(2\alpha)$. Expanding the proposal exponent gives
\begin{align*}
    \ell_\theta(x)
    &\overset{*}{=}
      \frac12 g(\theta^c)^\top(x-\theta) -\frac{\|x-\theta\|_2^2}{2\alpha} +\frac{\alpha_0}{2\alpha}g(\theta)^\top(x-\theta)\\
    &=\widetilde\alpha g(\theta)^\top(x-\theta) -\frac{\|x-\theta\|_2^2}{2\alpha}+\frac{\alpha_0}{2}g(\theta)^\top W(x-\theta)\\
    &=\widetilde\alpha g(\theta)^\top(x-\theta) -\frac{\|x-\theta\|_2^2}{2\alpha}+\frac{\alpha_0}{4}g(\theta)^\top
         \bigl(g(x)-g(\theta)\bigr)\\
    &\overset{*}{=} \widetilde\alpha g(\theta)^\top(x-\theta) -\frac{\|x-\theta\|_2^2}{2\alpha} +\frac{\alpha_0}{4}g(\theta)^\top g(x).
\end{align*}
The symbol $\overset{*}{=}$ indicates equality up to a term independent of $x$, which cancels upon normalization.

Since
\[
    U(x)-U(\theta)
    =g(\theta)^\top(x-\theta)
     +(x-\theta)^\top W(x-\theta),
\]
define
\[
    H_{\alpha,\alpha_0}
    =\frac{1}{2\alpha}I+\widetilde\alpha W
\]
and
\begin{align*}
    F_{\alpha,\alpha_0}(\theta,x)
    &=\widetilde\alpha\bigl(U(x)-U(\theta)\bigr) -(x-\theta)^\top H_{\alpha,\alpha_0}(x-\theta)
       +\frac{\alpha_0}{4}g(\theta)^\top g(x).
\end{align*}
The proposal can therefore be written as
\[
    q_{\alpha,\alpha_0}(x\mid\theta)
    =\frac{\exp(F_{\alpha,\alpha_0}(\theta,x))}
           {Z_{\alpha,\alpha_0}(\theta)},
\]
where
\[
    Z_{\alpha,\alpha_0}(\theta)
    =\sum_{x\in\Theta}\exp(F_{\alpha,\alpha_0}(\theta,x)).
\]

Set $r=\alpha_0/\alpha$ and define
\[
    \pi_{\alpha,\alpha_0}(\theta)
    =\frac{Z_{\alpha,\alpha_0}(\theta)e^{rU(\theta)}\pi(\theta)}
           {\sum_{x\in\Theta}Z_{\alpha,\alpha_0}(x)
             e^{rU(x)}\pi(x)}.
\]
Let $Z=\sum_{x\in\Theta}e^{U(x)}$ and
\[
    \mathcal{Z}_{\alpha,\alpha_0}
    =Z\sum_{x\in\Theta}Z_{\alpha,\alpha_0}(x)e^{rU(x)}\pi(x).
\]
Since $1+r=2\widetilde\alpha$, we obtain
\begin{align*}
    &\pi_{\alpha,\alpha_0}(\theta)
       q_{\alpha,\alpha_0}(x\mid\theta)=\frac{1}{\mathcal{Z}_{\alpha,\alpha_0}}
       \exp\!\Bigl(
           \widetilde\alpha\bigl[U(\theta)+U(x)\bigr]
           -(x-\theta)^\top H_{\alpha,\alpha_0}(x-\theta)
           +\frac{\alpha_0}{4}g(\theta)^\top g(x)
       \Bigr).
\end{align*}
This expression is symmetric in $\theta$ and $x$, so detailed balance holds for every $\alpha>0$ and $\alpha_0\ge0$. Thus the chain is reversible with respect to
$\pi_{\alpha,\alpha_0}$. All transition probabilities are positive on the finite state space, so this stationary distribution is unique.

\paragraph{Weak convergence.}
Suppose $\alpha_0=o(\alpha)$ as $\alpha\downarrow0$. Then $r\to0$, $\widetilde\alpha\to1/2$, and $\alpha_0\to0$. For $x=\theta$, the summand in $Z_{\alpha,\alpha_0}(\theta)$ is
\[
    \exp(F_{\alpha,\alpha_0}(\theta,\theta))
    =\exp\!\left(\frac{\alpha_0}{4}\|g(\theta)\|_2^2\right)
    \longrightarrow1.
\]

For $x\ne\theta$, the term $-\|x-\theta\|_2^2/(2\alpha)$ tends to $-\infty$, while the remaining terms in $F_{\alpha,\alpha_0}(\theta,x)$ remain bounded. Hence each off-diagonal summand tends to zero. Finiteness of $\Theta$ implies that
\[
    Z_{\alpha,\alpha_0}(\theta)\longrightarrow1,
    \qquad e^{rU(\theta)}\longrightarrow1
\]
uniformly over $\theta\in\Theta$. The stationary distribution formula then gives $\pi_{\alpha,\alpha_0}(\theta)\to\pi(\theta)$ for every $\theta$. Summing over the finite state space yields $\|\pi_{\alpha,\alpha_0}-\pi\|_1\to0$, and hence weak convergence.

\paragraph{Convergence rate with respect to the stepsizes.}
To obtain a quantitative bound, separate the diagonal contribution by writing
\[
    Z_{\alpha,\alpha_0}(\theta)
    =e^{\alpha_0\|g(\theta)\|_2^2/4}(1+R_\theta),
\]
where
\begin{align*}
    R_\theta
    &=\sum_{x\ne\theta}\exp\!\Bigl(
        \widetilde\alpha\bigl[U(x)-U(\theta)\bigr]-(x-\theta)^\top H_{\alpha,\alpha_0}(x-\theta)+\frac{\alpha_0}{4}g(\theta)^\top
        \bigl[g(x)-g(\theta)\bigr]\Bigr)\\
        &\ge0.
\end{align*}
All sums over $x\ne\theta$ below are over $x\in\Theta$.

Define
\[
    V(\theta)=rU(\theta)+\frac{\alpha_0}{4}\|g(\theta)\|_2^2,
    \quad
    \nu(\theta)=\frac{\pi(\theta)e^{V(\theta)}}
                     {\sum_{x\in\Theta}\pi(x)e^{V(x)}}.
\]
With $S=\sum_{\theta\in\Theta}\nu(\theta)R_\theta$, the stationary distribution becomes
\[
    \pi_{\alpha,\alpha_0}(\theta)
    =\frac{\nu(\theta)(1+R_\theta)}{1+S}.
\]
We bound $\|\pi_{\alpha,\alpha_0}-\nu\|_1$ and $\|\nu-\pi\|_1$ separately.

First, using the definition of $\nu$ and the identity
\[
    u^\top v-\frac{\|u\|_2^2+\|v\|_2^2}{2}
    =-\frac12\|u-v\|_2^2,
\]
we obtain
\begin{align*}
    \nu(\theta)R_\theta
    &=\sum_{x\ne\theta}\sqrt{\nu(\theta)\nu(x)}\,
      \exp\!\Bigl(
         -(x-\theta)^\top H_{\alpha,\alpha_0}(x-\theta)
         -\frac{\alpha_0}{8}\|g(x)-g(\theta)\|_2^2
      \Bigr).
\end{align*}
Let
\[
    \kappa_{\alpha,\alpha_0}
    =\frac{1+(\alpha+\alpha_0)\lambda_{\min}}{2\alpha}.
\]
For all sufficiently small $\alpha$, we have $\kappa_{\alpha,\alpha_0}\ge0$. The spectral bound and the unit-separation assumption then give, for $x\ne\theta$,
\begin{align*}
    (x-\theta)^\top H_{\alpha,\alpha_0}(x-\theta)
    &\ge\kappa_{\alpha,\alpha_0}\|x-\theta\|_2^2\ge\kappa_{\alpha,\alpha_0}.
\end{align*}
Since the squared-gradient term in the preceding exponent is nonpositive, summing over $\theta$ and applying Cauchy--Schwarz yields
\begin{align*}
    S
    &\le e^{-\kappa_{\alpha,\alpha_0}}
       \sum_{\theta\in\Theta}\sum_{x\ne\theta}
       \sqrt{\nu(\theta)\nu(x)}=e^{-\kappa_{\alpha,\alpha_0}}
       \left[\left(\sum_{\theta\in\Theta}\sqrt{\nu(\theta)}\right)^2-1\right]\\
    &\le (|\Theta|-1)e^{-\kappa_{\alpha,\alpha_0}}.
\end{align*}
Consequently,
\begin{align*}
    \|\pi_{\alpha,\alpha_0}-\nu\|_1
    &=\frac{1}{1+S}\sum_{\theta\in\Theta}
       \nu(\theta)|R_\theta-S|\le\frac{2S}{1+S}
     \le2(|\Theta|-1)e^{-\kappa_{\alpha,\alpha_0}}.
\end{align*}

Next, write $\operatorname{osc}_{\Theta}h =\max_{\theta\in\Theta}h(\theta)-\min_{\theta\in\Theta}h(\theta)$, and set
\[
    A=\operatorname{osc}_{\Theta}U,
    \qquad B=\operatorname{osc}_{\Theta}\|g\|_2^2.
\]
For $s\in[0,1]$, define
\[
    \nu_s(\theta)=\frac{\pi(\theta)e^{sV(\theta)}}
                          {\sum_{x\in\Theta}\pi(x)e^{sV(x)}}.
\]
Then $\nu_0=\pi$, $\nu_1=\nu$, and
\[
\frac{\mathrm{d}}{\mathrm{d}s}\nu_s(\theta)   =\nu_s(\theta)\bigl(V(\theta)-\mathbb{E}_{\nu_s}[V]\bigr).
\]

Integrating this identity gives
\begin{align*}
    \|\nu-\pi\|_1
    &\le \int_0^1
       \mathbb{E}_{\nu_s}
       \bigl[|V-\mathbb{E}_{\nu_s}[V]|\bigr]
       \,\mathrm{d}s\\
    &\le \frac12\operatorname{osc}_{\Theta}V
    \le \frac{A\alpha_0}{2\alpha}+\frac{B\alpha_0}{8}.
\end{align*}
The second inequality follows from Cauchy--Schwarz and $\operatorname{Var}_{\nu_s}(V)\le (\operatorname{osc}_{\Theta}V)^2/4$.

Combining the two estimates, we conclude that
\begin{align*}
    \|\pi_{\alpha,\alpha_0}-\pi\|_1
    &\le\frac{A\alpha_0}{2\alpha}+\frac{B\alpha_0}{8}
        +2(|\Theta|-1)e^{-\kappa_{\alpha,\alpha_0}}.
\end{align*}
For all sufficiently small $\alpha\le1$, we also have $\alpha_0\le\alpha_0/\alpha$. Thus, with
\[
    C=\max\!\left\{1,\frac A2+\frac B8,2(|\Theta|-1)\right\},
\]
we obtain
\[
    \|\pi_{\alpha,\alpha_0}-\pi\|_1
    \le C\left[
        \frac{\alpha_0}{\alpha}
        +\exp\!\left(
            -\frac{1+(\alpha+\alpha_0)\lambda_{\min}}{2\alpha}
        \right)
    \right].
\]
The constant $C$ depends only on $(\Theta,W,b)$ and is independent of the stepsizes. This proves the claimed bound.
\hfill$\square$

\section{Proof of Lemma~\ref{non-lemma} and Theorem~\ref{infer}}

\textit{Proof of Lemma~\ref{non-lemma}.}
Fix $\alpha>0$ and $\alpha_0\ge0$. Recall that $\Theta$ is finite and that the projection set $K$ is closed and convex and contains $\Theta$. Write $q(\theta'\mid\theta)$ for the cDMALA proposal obtained from the projected intermediate
\[
    \theta^c=\operatorname{Proj}_K\!\left(
        \theta+\frac{\alpha_0}{2}\nabla U(\theta)
    \right).
\]
The proposal is given by
\[
    q(\theta'\mid\theta)\propto
    \exp\!\left\{
        \frac12\nabla U(\theta^c)^\top(\theta'-\theta^c)
        -\frac{\|\theta'-\theta^c\|_2^2}{2\alpha}
    \right\}.
\]
Define
\begin{align*}
    v_\theta&=\frac12\nabla U(\theta^c)
        +\frac{\theta^c-\theta}{\alpha},\\
    \ell_\theta(x)&=v_\theta^\top(x-\theta)
        -\frac{\|x-\theta\|_2^2}{2\alpha}.
\end{align*}
Expanding the squared distance and cancelling terms that do not depend on $\theta'$ gives
\[
    q(\theta'\mid\theta)
    =\frac{\exp(\ell_\theta(\theta'))}
        {\sum_{x\in\Theta}\exp(\ell_\theta(x))}.
\]

Let
\[
    D=\max_{x,y\in\Theta}\|x-y\|_2,
    \qquad
    a\in\operatorname*{arg\,min}_{x\in\Theta}
        \|\nabla U(x)\|_2,
\]
and set $G=\|\nabla U(a)\|_2+LD$. By convexity of the norm, $\|z-a\|_2\le D$ for every $z\in\operatorname{conv}(\Theta)$. Assumption~\ref{l-lip} therefore gives
\[
    \|\nabla U(z)\|_2
    \le\|\nabla U(a)\|_2+L\|z-a\|_2
    \le G.
\]
In particular, integrating along the line segment joining any $x,y\in\Theta$ yields
\begin{align*}
    |U(y)-U(x)|
    &=\left|\int_0^1
        \nabla U(x+t(y-x))^\top(y-x)\,\mathrm{d}t\right|\\
    &\le G\|y-x\|_2\le GD.
\end{align*}

Since $\theta\in K$, nonexpansiveness of the projection implies
\begin{align*}
    \|\theta^c-\theta\|_2
    &=\left\|\operatorname{Proj}_K\!\left(
        \theta+\frac{\alpha_0}{2}\nabla U(\theta)
        \right)-\operatorname{Proj}_K(\theta)\right\|_2\\
    &\le\frac{\alpha_0}{2}\|\nabla U(\theta)\|_2
    \le\frac{\alpha_0G}{2}.
\end{align*}
Applying Assumption~\ref{l-lip} once more, we obtain
\begin{align*}
    \|\nabla U(\theta^c)\|_2
    &\le\|\nabla U(\theta)\|_2
        +L\|\theta^c-\theta\|_2\le\left(1+\frac{L\alpha_0}{2}\right)G.
\end{align*}
Consequently,
\[
    \|v_\theta\|_2
    \le\left(\frac12+\frac{\alpha_0}{2\alpha}
        +\frac{L\alpha_0}{4}\right)G.
\]

For any $x,y,\theta\in\Theta$, both $\|x-\theta\|_2^2$ and $\|y-\theta\|_2^2$ belong to $[0,D^2]$. Hence
\begin{align*}
    |\ell_\theta(x)-\ell_\theta(y)|
    &\le\|v_\theta\|_2\|x-y\|_2+\frac{\bigl|\|x-\theta\|_2^2
            -\|y-\theta\|_2^2\bigr|}{2\alpha}\\
    &\le\frac{D^2}{2\alpha}
        +\left(\frac12+\frac{\alpha_0}{2\alpha}
            +\frac{L\alpha_0}{4}\right)DG=:B_{\alpha,\alpha_0}.
\end{align*}
Writing $N=|\Theta|$, this gives the uniform proposal bound
\[
    q(\theta'\mid\theta)
    =\frac{1}{\sum_{x\in\Theta}
        \exp(\ell_\theta(x)-\ell_\theta(\theta'))}
    \ge\frac{\exp(-B_{\alpha,\alpha_0})}{N}.
\]
On the other hand, the bound on $|U(x)-U(\theta')|$ implies
\begin{align*}
    \pi(\theta')
    &=\frac{\exp(U(\theta'))}{\sum_{x\in\Theta}\exp(U(x))}\\
    &=\frac{1}{\sum_{x\in\Theta}\exp(U(x)-U(\theta'))}
    \le\frac{\exp(DG)}{N}.
\end{align*}
Combining these inequalities, we obtain
\[
    q(\theta'\mid\theta)
    \ge\epsilon_{\alpha,\alpha_0}\pi(\theta'),
    \qquad\theta,\theta'\in\Theta,
\]
where
\begin{align*}
    \epsilon_{\alpha,\alpha_0}
    &=\exp(-B_{\alpha,\alpha_0}-DG)\\
    &=\exp\!\left[
        -\frac{D^2}{2\alpha}
        -\left(\frac32+\frac{\alpha_0}{2\alpha}
            +\frac{L\alpha_0}{4}\right)DG
    \right].
\end{align*}

For $\theta'\ne\theta$, the Metropolis--Hastings transition probability satisfies
\begin{align*}
    p(\theta'\mid\theta)
    &=\min\!\left\{
        q(\theta'\mid\theta),
        \frac{\pi(\theta')}{\pi(\theta)}q(\theta\mid\theta')
    \right\}\\
    &\ge\epsilon_{\alpha,\alpha_0}\pi(\theta'),
\end{align*}
because the same proposal bound applies in both directions. When $\theta'=\theta$, the self-proposal is accepted with probability one, and rejected proposals add to the probability of remaining at $\theta$. Thus
\[
    p(\theta\mid\theta)\ge q(\theta\mid\theta)
    \ge\epsilon_{\alpha,\alpha_0}\pi(\theta).
\]
We have therefore established
\[
    p(\theta'\mid\theta)
    \ge\epsilon_{\alpha,\alpha_0}
    \frac{\exp(U(\theta'))}
        {\sum_{x\in\Theta}\exp(U(x))},
    \qquad\theta,\theta'\in\Theta,
\]
which proves Lemma~\ref{non-lemma}.

\medskip
\textit{Proof of Theorem~\ref{infer}.}
The Metropolis--Hastings construction ensures detailed balance with respect to $\pi$. Indeed, for $\theta'\ne\theta$,
\[
    \pi(\theta)p(\theta'\mid\theta)
    =\min\!\left\{
        \pi(\theta)q(\theta'\mid\theta),
        \pi(\theta')q(\theta\mid\theta')
    \right\},
\]
which is symmetric in $\theta$ and $\theta'$. Thus $\pi$ is invariant for $P$. Moreover, Lemma~\ref{non-lemma} implies that all transition probabilities are positive, so the
chain is irreducible and aperiodic.

Write $\epsilon=\epsilon_{\alpha,\alpha_0}\in(0,1]$ and let $\Pi$ denote the kernel with every row equal to $\pi$. If $\epsilon<1$, the minorization condition allows us to define the Markov kernel
\[
    R(\theta,A)
    =\frac{P(\theta,A)-\epsilon\pi(A)}{1-\epsilon},
    \qquad A\subseteq\Theta.
\]
Then $P=\epsilon\Pi+(1-\epsilon)R$ and $\pi R=\pi$. For any initial distribution $\mu$, contraction of total variation under a Markov kernel gives
\begin{align*}
    \|\mu P-\pi\|_{\mathrm{TV}}
    &=(1-\epsilon)\|\mu R-\pi R\|_{\mathrm{TV}}\\
    &\le(1-\epsilon)\|\mu-\pi\|_{\mathrm{TV}}.
\end{align*}

Iterating this inequality yields
\[
    \sup_{\theta\in\Theta}
    \|P^n(\theta,\cdot)-\pi\|_{\mathrm{TV}}
    \le(1-\epsilon_{\alpha,\alpha_0})^n,
    \qquad n\ge1.
\]
If $\epsilon=1$, the minorization condition implies $P=\Pi$, and the same conclusion holds. This proves uniform ergodicity.

Finally, because $\Theta$ is finite, every real-valued function $f:\Theta\to\mathbb{R}$ is bounded and satisfies $\mathbb{E}_\pi[f^2]<\infty$. Corollary~5 of
\citet{2004mathJ} therefore implies that, for any initial distribution,
\[
    \sqrt{n}\!\left(
        \frac1n\sum_{i=1}^n f(X_i)-\mathbb{E}_\pi[f]
    \right)
    \xrightarrow{d}\mathcal{N}(0,\sigma_f^2),
\]
where $\sigma_f^2\ge0$ is finite. In particular, the asymptotic variance admits the representation
\[
    \sigma_f^2
    =\operatorname{Var}_\pi(f(X_0))
    +2\sum_{k=1}^{\infty}
        \operatorname{Cov}_\pi(f(X_0),f(X_k)),
\]
where the covariances are evaluated under stationarity.

The series converges absolutely by uniform ergodicity and boundedness of $f$. The case $\sigma_f^2=0$ is understood as convergence to the point mass at zero. This completes
the proof of Theorem~\ref{infer}.\hfill$\square$

\section{Additional Experiments Results and Setting Details}
\label{moredetail}
\subsection{Hyperparameter Settings}
The key hyperparameters used for the compared methods are summarized as follows:

\begin{table}[h]
\centering
\caption{Hyperparameter settings for all experiments.}
\label{T:hyperparams}
\begin{tabular}{@{}l|cccccc@{}}
\toprule
\textbf{Sampler} & \textbf{GWG} & \textbf{DULA} & \textbf{DMALA} & \textbf{ACS} & \textbf{cDULA} & \textbf{cDMALA} \\ \midrule
\multicolumn{7}{l}{\textbf{Table 1. General setup}} \\ \midrule
\textbf{Hyperparameter} & - & $\alpha$ & $\alpha$ & [$\beta_{\min}, \beta_{\max}$] & $\alpha, \alpha_0$ & $\alpha, \alpha_0$ \\ \midrule
\multicolumn{7}{l}{\textbf{Table 2. Ising sample}} \\ \midrule
\textbf{Hyperparameter} & - & 0.2 & 0.4 & [0.5, 0.95] & 0.4, 0.2 & 0.4, 0.2 \\ \midrule
\multicolumn{7}{l}{\textbf{Table 3. RBM sample and learning}} \\ \midrule
\textbf{Hyperparameter} & - & 0.1 & 0.2 & [0.5, 0.95] & 0.2, 0.04 & 0.2, 0.04 \\ \midrule
\multicolumn{7}{l}{\textbf{Table 4. Ising learning}} \\ \midrule
\textbf{Hyperparameter} & - & 0.1 & 0.2 & [0.5, 0.95] & 0.2, 0.01 & 0.2, 0.01 \\ \midrule
\multicolumn{7}{l}{\textbf{Table 5. EBM learning}} \\ \midrule
\textbf{Hyperparameter} & - & 0.1 & 0.15 & [0.5, 0.95] & 0.15, 0.01 & 0.15, 0.01 \\
\bottomrule
\end{tabular}
\end{table}

We briefly introduce the hyperparameters used in different methods. GWG requires no additional hyperparameters, as it follows the Gibbs principle by updating one coordinate at a time based on gradient information. The parameter $\alpha$ in DLP and cDLS denotes the stepsize, analogous to that in continuous Langevin algorithms: a larger $\alpha$ leads to higher discretization error and potential divergence, whereas a smaller $\alpha$ results in more stable updates but requires more iterations for convergence. The parameter $\beta$ in ACS serves as a balancing parameter, where a cyclical schedule is employed to generate a sequence of $\{\beta_k\}$. Correspondingly, a heuristic procedure is used to determine the associated stepsizes $\{\alpha_k\}$. Further implementation details can be found in~\cite{pynadath_gradient-based_2024}. The $\alpha_0$ in cDLS controls the magnitude of exploration and is typically set not to exceed $\alpha$.

\subsection{Sampling from Ising Models}
\label{ising_exp}
We adopt the experiment setting of \citet{zhang22_dlp}. The energy of the Ising model is defined as, 
\begin{equation*}
    \log(p(x)) = a x^\top Jx + b^\top x
\end{equation*}
where $a$ controls the connectivity strength and $J$ is an adjacency matrix whose elements are either 0 or 1. If $J = 0$, then the model becomes a factorized Bernoulli distribution. In our experiments, $J$ is the adjacency matrix of a 2D lattice graph. cDULA and cDMALA use the same stepsize tuple (0.4,0.2). We run all methods for the same number of iterations. The results are shown in Figure \ref{fig:ising-sampling}. We can clearly observe that our methods outperform other baselines on all connectivity strengths. These three coupling strengths respectively correspond to real scenarios within the Ising model dominated by a strong external field, strong internal interactions, and the absence of an external field.

\begin{figure}[ht]
\begin{center}
\centerline{
\begin{tabular}{ccccc}
\includegraphics[width=0.3\columnwidth]{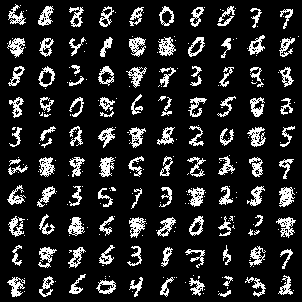}&
\includegraphics[width=0.3\columnwidth]{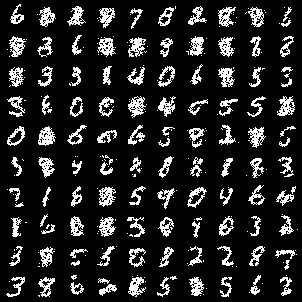}&
\includegraphics[width=0.3\columnwidth]{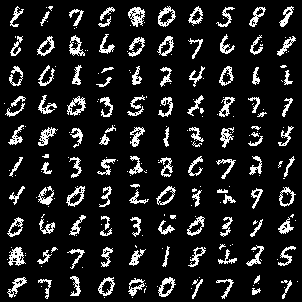}
\\
(a) GWG & (b) DULA & (c) DMALA \\
\includegraphics[width=0.3\columnwidth]{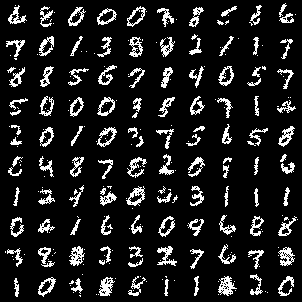}&
\includegraphics[width=0.3\columnwidth]{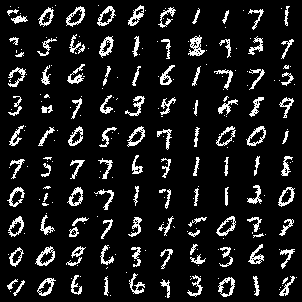}&
\includegraphics[width=0.3\columnwidth]{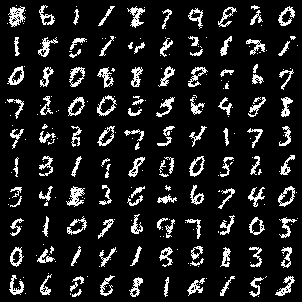}
\\
(d) ACS &(e) cDULA &(f) cDMALA
\end{tabular}
}
\caption{Generated samples from an RBM trained on MNIST. Our methods generate images that are closer to ground-truth samples.}
\label{fig:mnist-generate}
\end{center}
\end{figure}

\subsection{Sampling from RBMs}
\label{rbm_exp}
\paragraph{RBM Overview} We will give a brief overview of the Blocks-Gibbs sampler used to represent the ground truth of the RBM distribution. For a more in-depth explanation, see \citet{grathwohl2021oops}. Given the hidden units $h$ and the sample $x$, we define the RBM distribution as follows:
\begin{equation}
    \log(p(x,h)) = h^\top Wx + b^\top x +c^\top h - \log(Z)
\end{equation}
where $Z$ is the normalizing constant for the distribution. The sample $x$ is represented by the visible layer with units corresponding to the sample space dimension, and $h$ represents the model capacity. It can be shown that the marginal distributions are as follows: 
\begin{align*}
    p(x|h) &= \text{Bernoulli}(Wx+c)\\
    p(h|x) &=\text{Bernoulli}(W^\top h +b )\\
    \log(p(x))& = \sum_{i}\text{Softplus}(Wx+ a)_i + b^\top x - \log(z).
\end{align*}
The Block-Gibbs sampler updates $x$ and $h$ alternatively, allowing for many of the coordinates to get changes at the same time, due to utilizing the specific structure of the RBM model.

\paragraph{Experiment Setup} Similar to the experimental setup of \citet{zhang22_dlp,pynadath_gradient-based_2024}, we use RBM models with 500 hidden units and 784 visible units. We adopt the same training protocol, except that we fine-tune the learning rate of Omniglot. From simpler MNIST-like data sets, we only train for a single pass through the dataset, while for more complicated datasets, we train for 3000 iterations to better represent the character and generate more realistic samplers. We include the generated images in Figure \ref{fig:datasets-generate} to demonstrate that these models have learned the dataset reasonably well.

\paragraph{Sampler Configuration} For GWG, we use the same setting as \cite{grathwohl2021oops}. For DLP, we set the stepsize to 0.2 and 0.1 alternatively with MH correction and without MH correction. For cDLS, we use $\alpha = 0.2, \alpha_0 = 0.04$.

\paragraph{Sampling Speed}
While the run time can vary depending on the specific implementation of a given sampling algorithm, we illustrate the efficiency of cDULA in Figure \ref{fig:datasets-time}. cDULA is able to capture the efficiency of DMALA without Metropolis-Hastings correction, which significantly improves the convergence speed and generates more diverse samples. 

\paragraph{Effective sample size}
We find that the continuous exploration allows us to get closer to the high probability region before discrete sampling, allowing for larger steps of cDLS. In addition to accelerating the speed of convergence of the distribution, another significant benefit is the improvement in effective sample size (ESS). We run 100 chains in parallel with 5,000 iterations. Table \ref{T:rbm_sampling_ess} shows the ESS of the sampling of the RBM model, and it can be seen that our approach significantly improves the effective sample size.

\begin{table}[h]
\caption{Effective sample size for RBM sampling. Our method outperforms gradient-based baselines across all datasets.}
\label{T:rbm_sampling_ess}
\begin{center}
\begin{tabular}{@{}l|cccc|cc@{}}
                \toprule
		Dataset	&  GWG   & DULA & DMALA    &ACS& cDULA &cDMALA \\  \midrule
		MNIST	&  151.22\fs{553.28}  &397.86\fs{1051.08}  & 676.07\fs{1269.37}  & 878.55\fs{768.21}&1948.68\fs{1868.10}   & 989.63\fs{1518.10}   	\\
		eMNIST	&  143.49\fs{513.91}  &312.11\fs{939.11}     &262.66\fs{755.76}     &478.32\fs{372.79}&1305.44\fs{1802.20}   & 587.28\fs{1088.37}   	\\
		kMNIST	& 143.08\fs{554.69}      &381.70\fs{1023.72}     &518.35\fs{1059.64}     &799.86\fs{873.49}& 1601.81\fs{1829.77}  &  721.82\fs{1218.88}  	\\
        Fashion &  43.76\fs{159.14}     & 184.00\fs{630.67}    &711.49\fs{1232.28}     &977.23\fs{1029.32}&1357.86\fs{1555.12}   &781.11\fs{1387.46}    	\\
		Caltech	&  123.20\fs{446.86}     &222.62\fs{703.02}     &  501.88\fs{796.30}   &789.21\fs{891.79}&860.05\fs{862.92}   & 705.36\fs{932.25}   	\\
        Omniglot&   83.33\fs{288.10}    & 101.73\fs{524.26}    & 428.52\fs{982.70}    &573.49\fs{807.91}& 709.58\fs{1395.64}  & 504.40\fs{1104.62}   	\\
        \bottomrule
		\end{tabular}
\end{center}
\end{table}

\begin{table}[ht]
\caption{Improvement on average acceptance probability.}
\label{T:acc_pro}
\begin{center}
		\begin{tabular}{@{}lcc|ccc@{}}
                \toprule
		Dataset	&  DMALA   & cDMALA&Dataset	&  DMALA   & cDMALA \\  
        \midrule
		MNIST	&   0.5307   &0.6595   &Fashion &  0.5752   & 0.7025  \\
		eMNIST	&   0.5415   &0.6706   &Caltech	&  0.5339   & 0.7095  \\
		kMNIST	&   0.5307   &0.6595   &Omniglot& 0.7430    & 0.8191  \\
        \bottomrule
		\end{tabular}
\end{center}
\end{table}

\begin{figure}[ht]
\begin{center}
\centerline{
\begin{tabular}{ccccc}
\includegraphics[width=0.3\columnwidth]{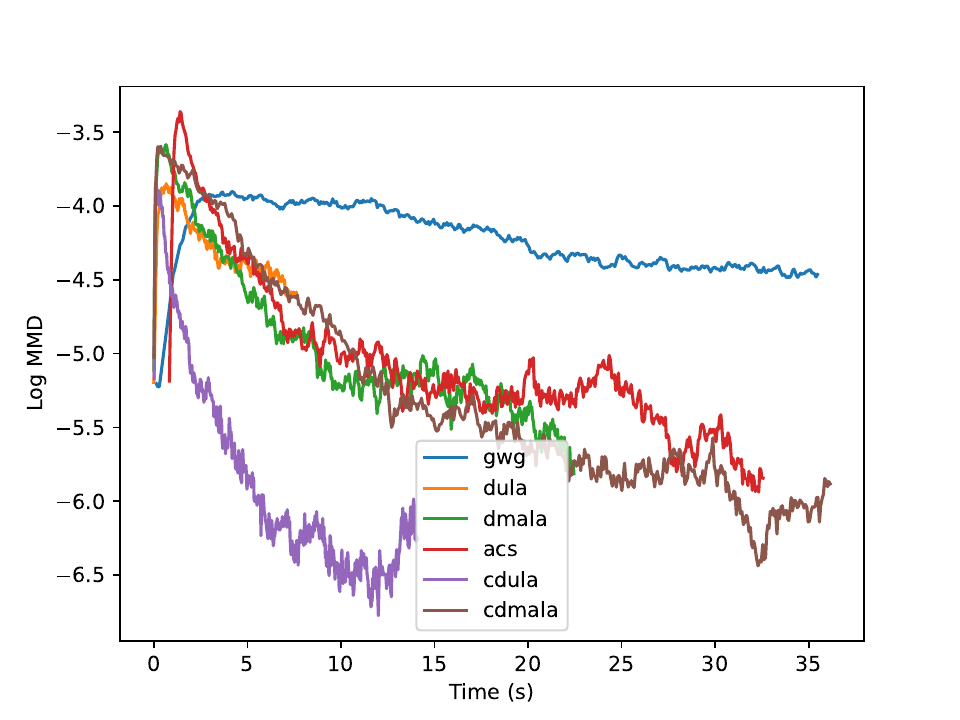}&
\includegraphics[width=0.3\columnwidth]{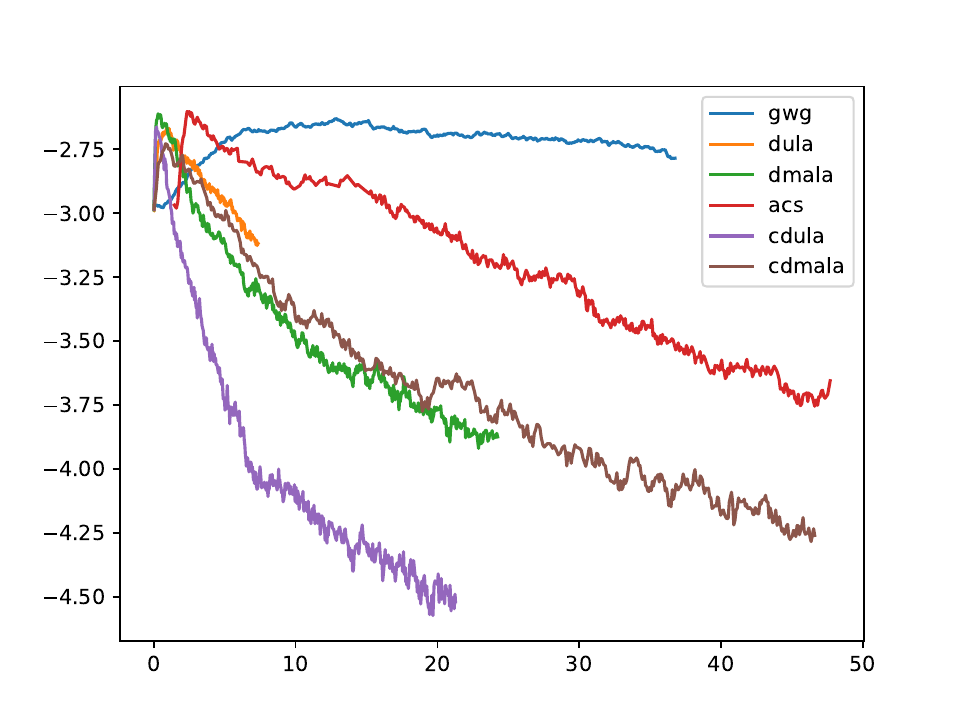}&
\includegraphics[width=0.3\columnwidth]{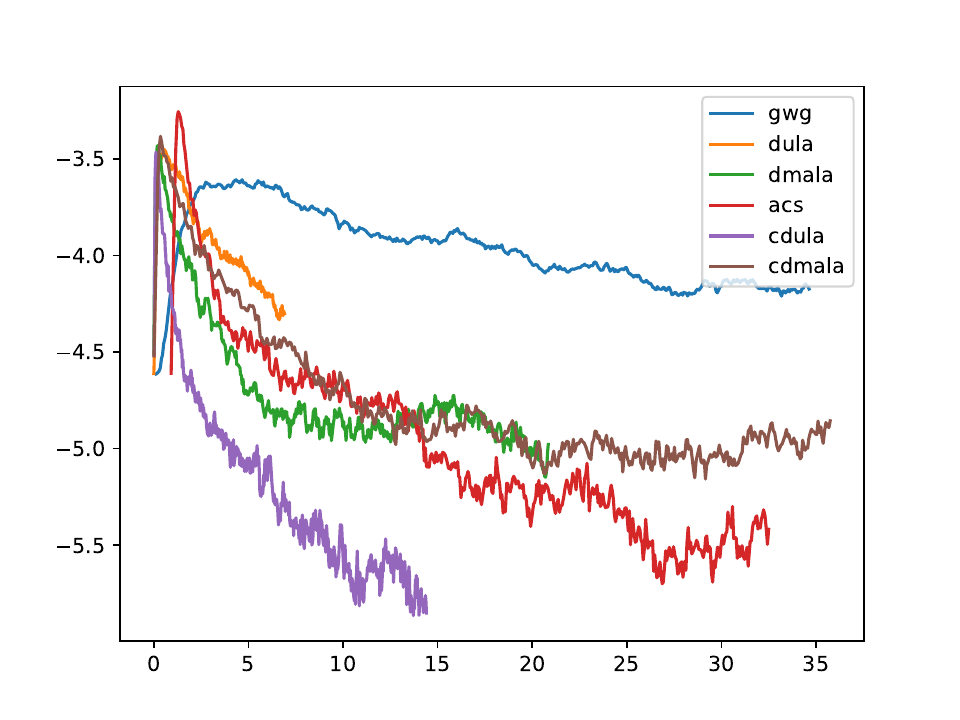}
\\
(a) MNIST & (b) kMNIST & (c) eMNIST\\

\includegraphics[width=0.3\columnwidth]{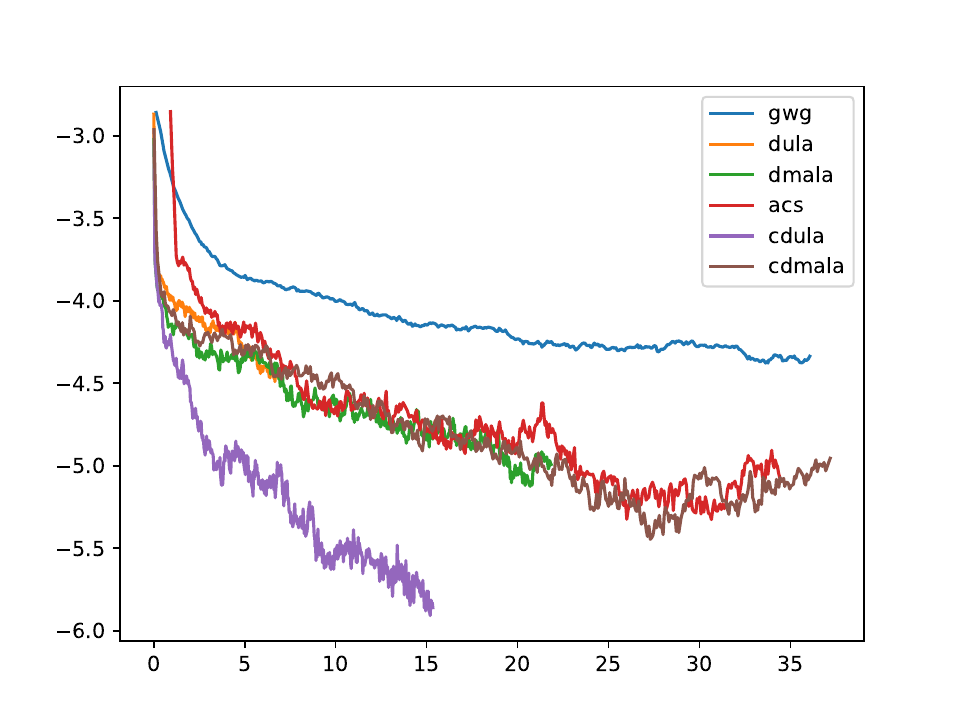}&
\includegraphics[width=0.3\columnwidth]{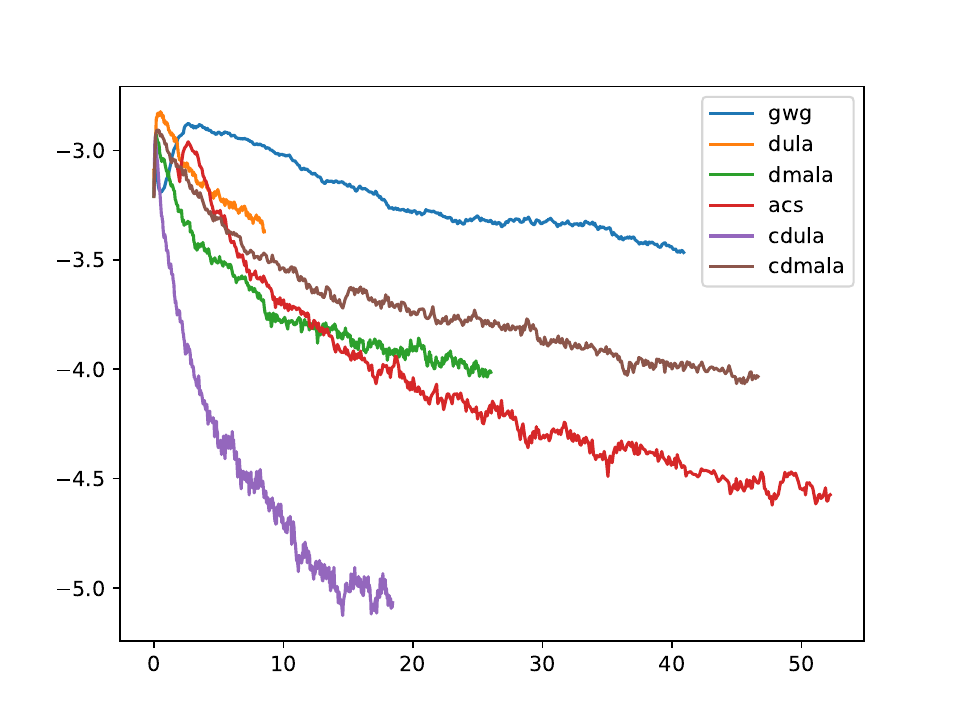}&
\includegraphics[width=0.3\columnwidth]{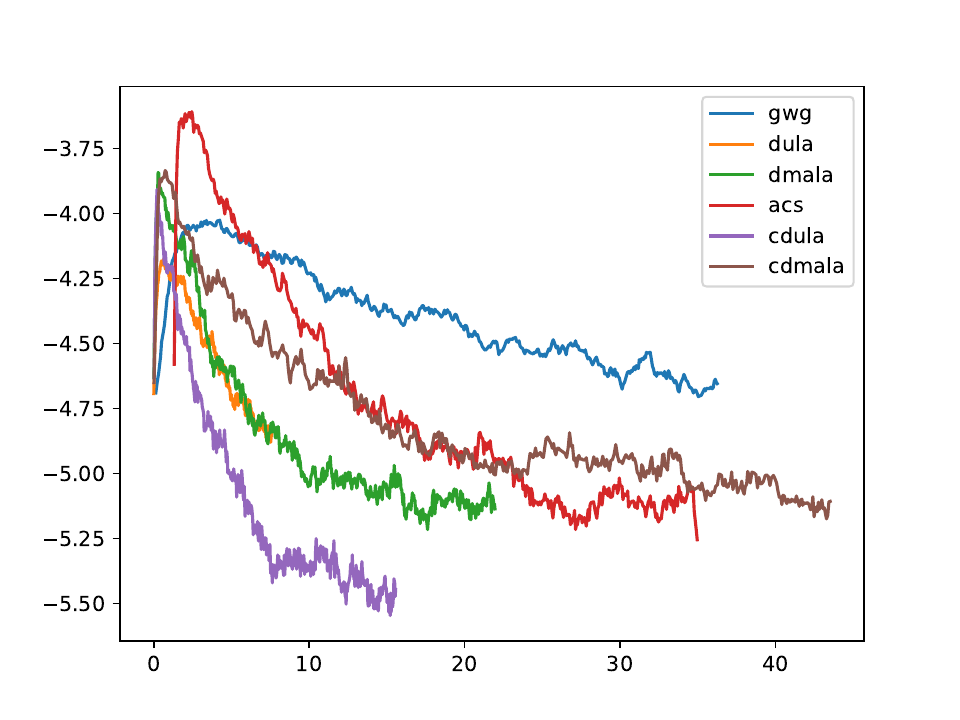}
\\
(d) Fashion &(e) Caltech &(f) Omniglot
\end{tabular}
}
\caption{RBM Sampling with 5,000 sampling steps with results measured against time in seconds. cDULA is competitive both in terms of accuracy and efficiency.}
\label{fig:datasets-time}
\end{center}
\end{figure}

\begin{figure}
\begin{center}
\centerline{
\begin{tabular}{ccccc}
\includegraphics[width=0.2\columnwidth]{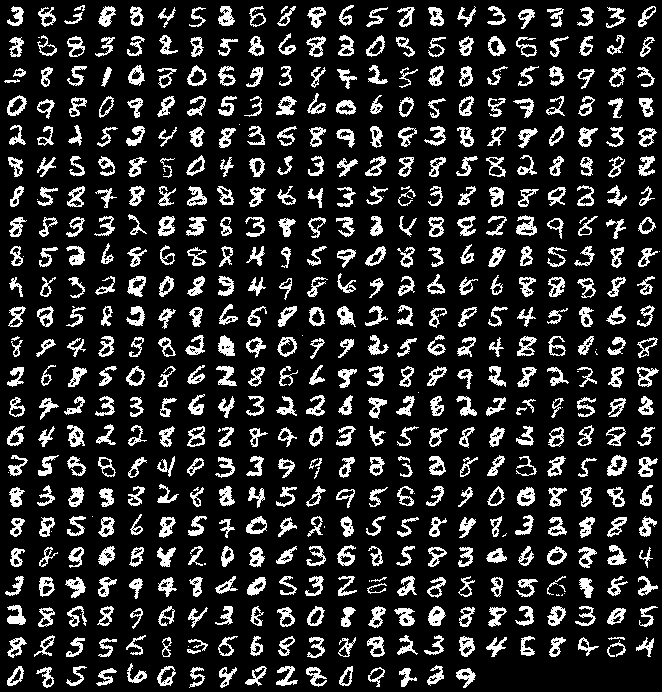}&
\includegraphics[width=0.2\columnwidth]{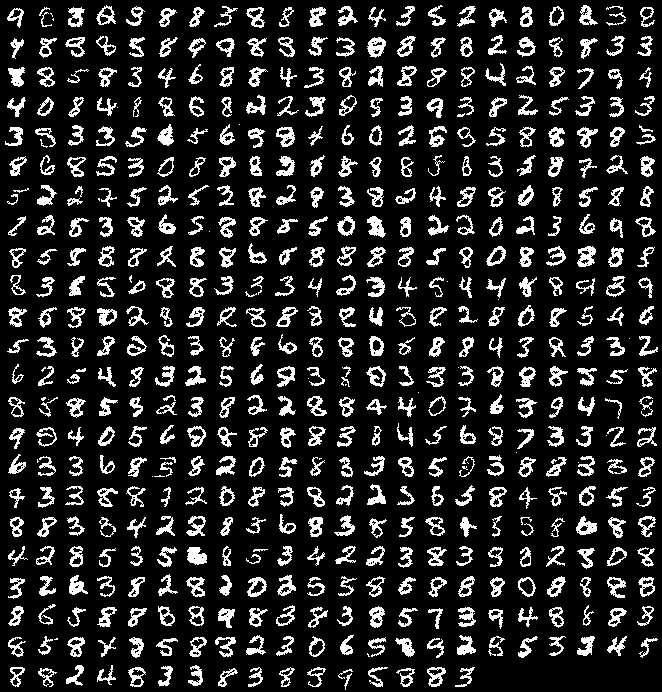}&
\includegraphics[width=0.2\columnwidth]{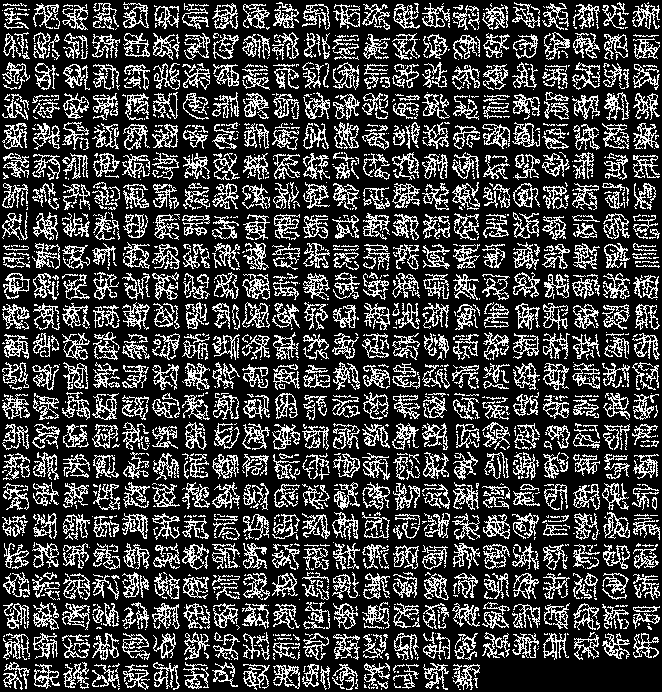}&
\includegraphics[width=0.2\columnwidth]{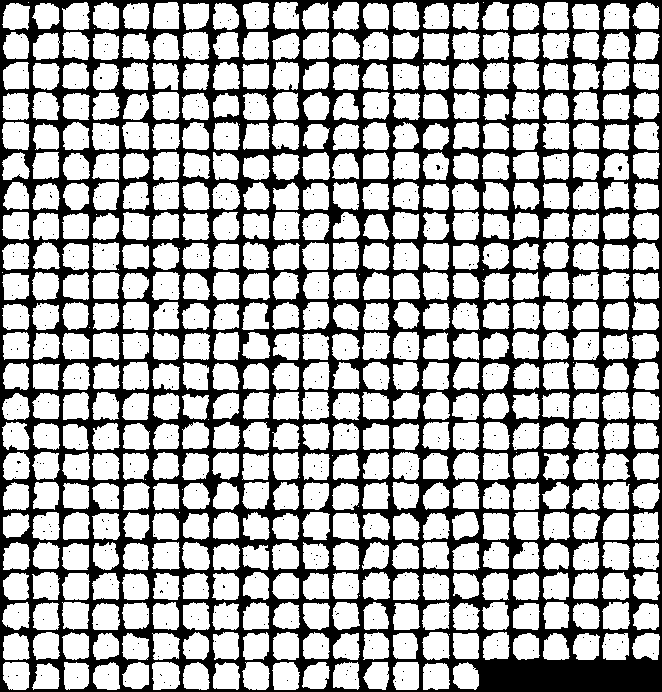}
\\
\includegraphics[width=0.2\columnwidth]{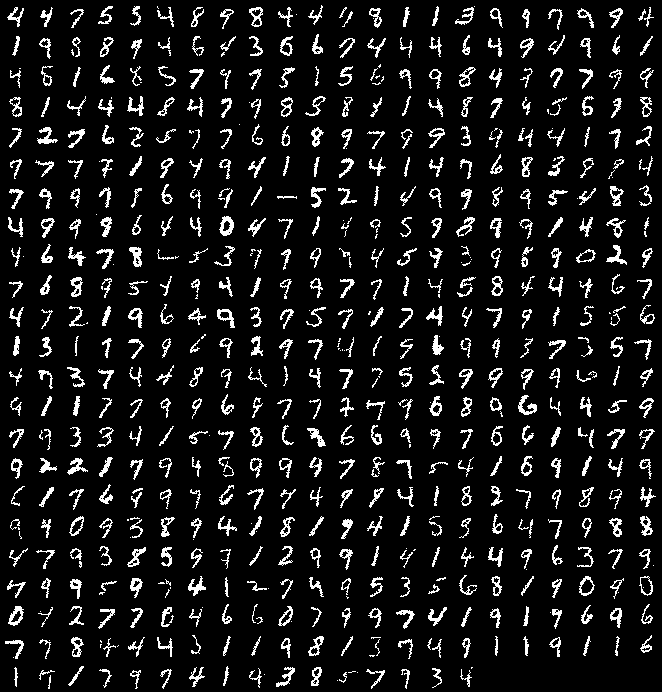}&
\includegraphics[width=0.2\columnwidth]{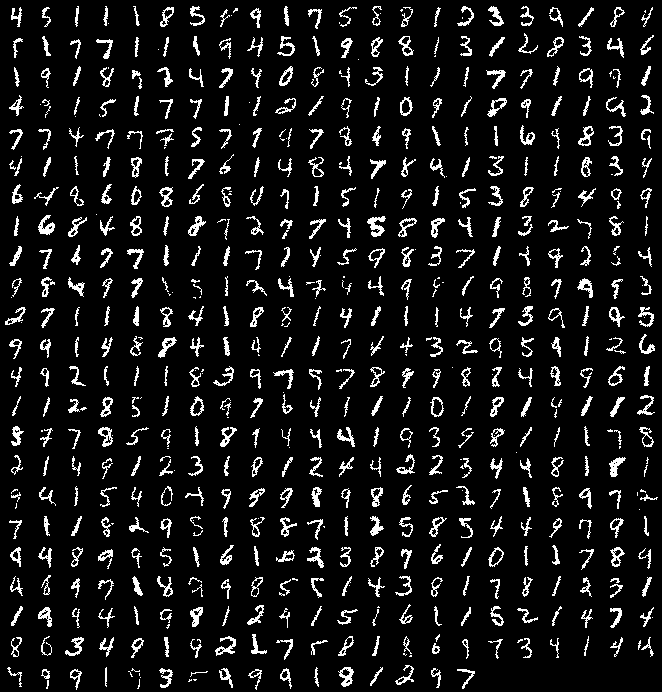}&
\includegraphics[width=0.2\columnwidth]{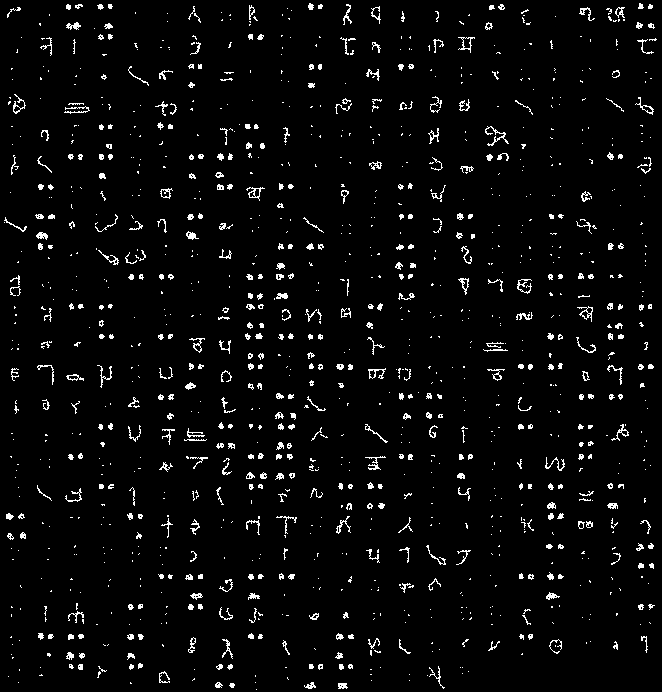}&
\includegraphics[width=0.2\columnwidth]{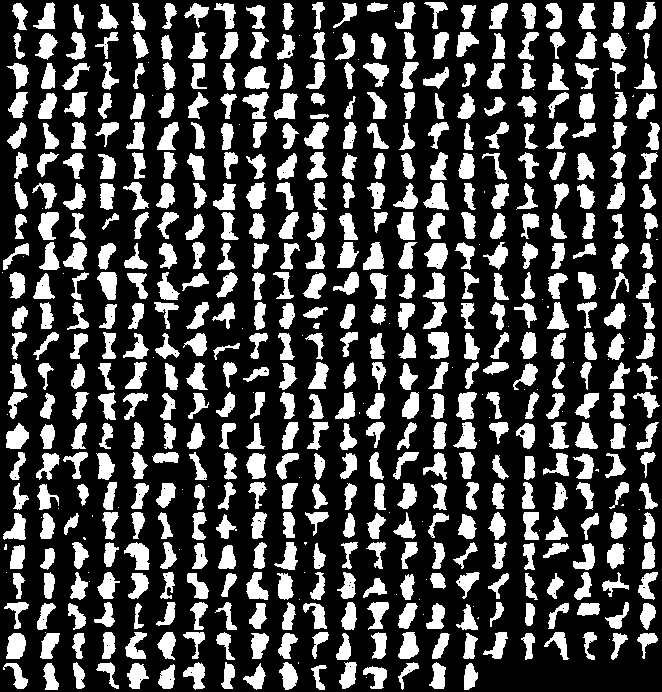}
\\
\end{tabular}
}
\caption{Left to right: Static MNIST, Dynamic MNIST, Omniglot, Caltech Silhouettes. Top: cDULA. Bottom: cDMALA.}
\label{fig:ebm_gen}
\end{center}
\end{figure}

\begin{figure}[ht]
\begin{center}
\centerline{
\begin{tabular}{ccccc}
\includegraphics[width=0.9\columnwidth,height=0.72\textheight,keepaspectratio]{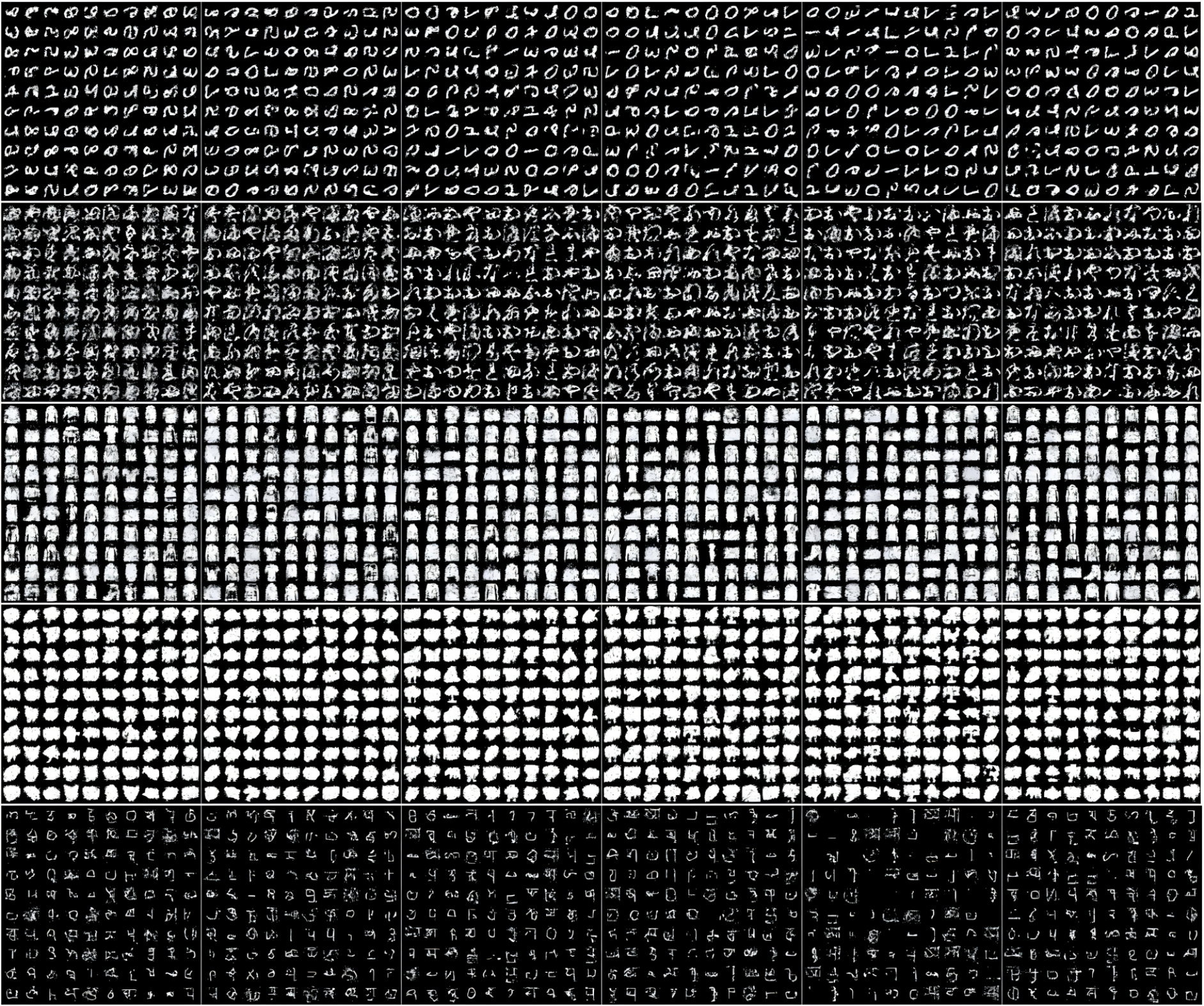}
\end{tabular}
}
\caption{Images generated from RBMs trained by Constactive-Divergence with Block-Gibbs. Top to Bottom: eMNIST, kMNIST, Fashion, Caltech, Omniglot; Left to right: GWG, DULA, DMALA, ACS, cDULA and cDMALA.}
\label{fig:datasets-generate}
\end{center}
\end{figure}

\subsection{Learning Energy-based Models}
\label{ebm}
Energy-based models (EBMs) have demonstrated remarkable success across various machine learning domains~\citep{lecun2006tutorial}. An EBM defines a probability distribution as
\begin{equation}
    f_{\theta}(x) = \frac{1}{Z_{\theta}}\exp(-E_{\theta}(x))
\end{equation}
where $E_{\theta}$ is a function parameterized by $\theta$ and $Z_{\theta}$ is the normalizing constant.\footnote{In the general formulation, the energy function appears as $\exp(-\beta E_{\theta}(x))$, where $\beta$ denotes the inverse temperature. 
In this work, following common practice in discrete sampling literature~\citep{grathwohl2021oops,zhang22_dlp}, we set $\beta=1$ for simplicity without loss of generality.
}
Training EBMs typically involves maximizing the log-likelihood,
\begin{equation}
    \mathcal{L}(\theta)\overset{\bigtriangleup}{=}\mathbb{E}_{x\sim p_{data}}\!\left[\log f_{\theta}(x)\right].
\end{equation}
Since computing $Z_{\theta}$ directly is usually infeasible, the optimization instead relies on estimating the gradient of the log-likelihood~\citep{song2021train}:
\begin{equation}
    \nabla\mathcal{L}(\theta) 
    = \mathbb{E}_{x \sim p_\theta}\!\left[ \nabla_\theta E_\theta (x) \right]
    - \mathbb{E}_{x \sim p_{data}}\!\left[ \nabla_\theta E_\theta (x) \right].
\end{equation}
While the second expectation can be easily computed from data samples, the first requires drawing samples from the model distribution $p_\theta$, which is often the computational bottleneck. Consequently, the efficiency and quality of the sampler directly influence the training dynamics and the overall performance of EBMs. For all the experiments in this section, we use the stepsize $\alpha$ to be 0.1 for cDULA and 0.15 for cDMALA, $\alpha_0$ to be 0.01 for the two.

\begin{table}[ht]
\caption{Log likelihood scores for EBM learning on test data as estimated by AIS. cDLS is able to achieve better results than the baselines. Previous results are mainly taken from \citet{pynadath_gradient-based_2024}.}
%\label{T:ebm_learn}
\begin{center}
		\begin{tabular}{@{}l|ccccc|cc@{}}
                \toprule
		Dataset	            & Gibbs   &  GWG    &DULA    & DMALA  & ACS & cDULA   &cDMALA     \\ \midrule
		MNIST	            & -117.17 &  -80.01 & -81.20 & -79.93 & -79.76 & -80.42  & \textbf{-79.55}	\\
        Dynamic MNIST       & -121.19 &  -80.51 & -80.06 & -80.13 & -79.70 & \textbf{-79.50}  & -79.62 	\\
		Omniglot            & -142.06 &  -94.72 & -127.68& -100.08& -91.32 & -111.72 & \textbf{-91.01}    \\  
		Caltech Silhouettes	& -163.50 &  -96.20 & -114.82& -99.35 & -88.34 & -102.56 & \textbf{-87.82}	\\
        \bottomrule 
		\end{tabular}
\end{center}
\end{table}

\subsubsection{Learning Ising Models}
Following \citet{grathwohl2021oops,zhang22_dlp}, we consider a $25 \times 25$ Ising model and generate data by running the Gibbs sampler. In this setting, the energy function $E_{\theta}$ corresponds to an Ising model parameterized by a learnable adjacency matrix $\hat{W}$. To evaluate the quality of different samplers, we compute the root mean squared error (RMSE) between the estimated $\hat{W}$ and the ground-truth $W$.

\begin{figure}[ht]
\begin{center}
\centerline{
\begin{tabular}{cc}
\includegraphics[width=0.35\columnwidth]{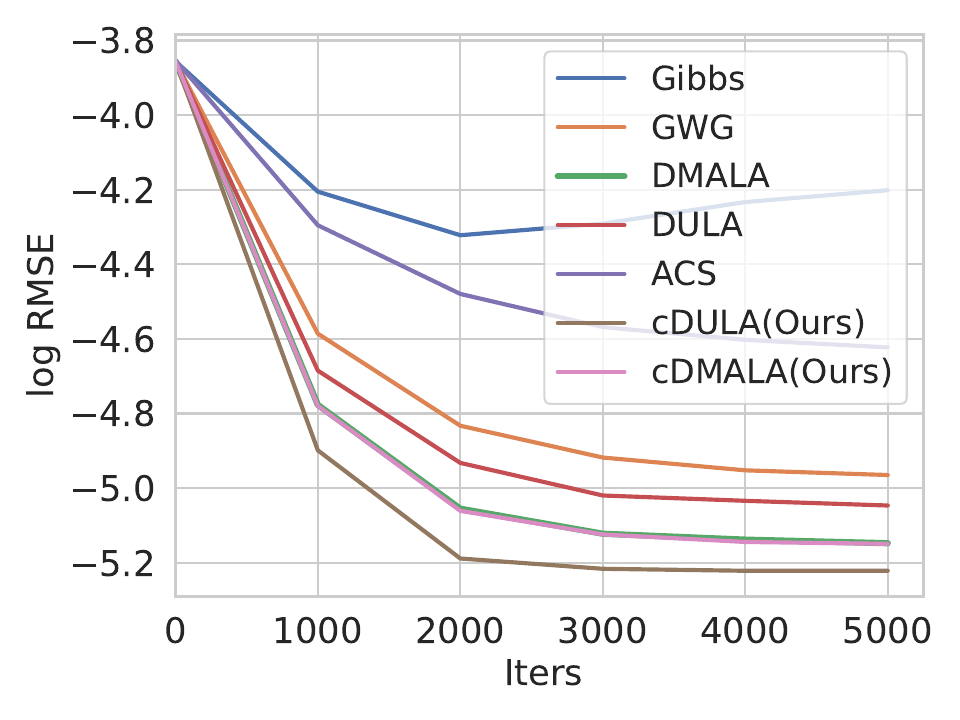}&
\includegraphics[width=0.35\columnwidth]{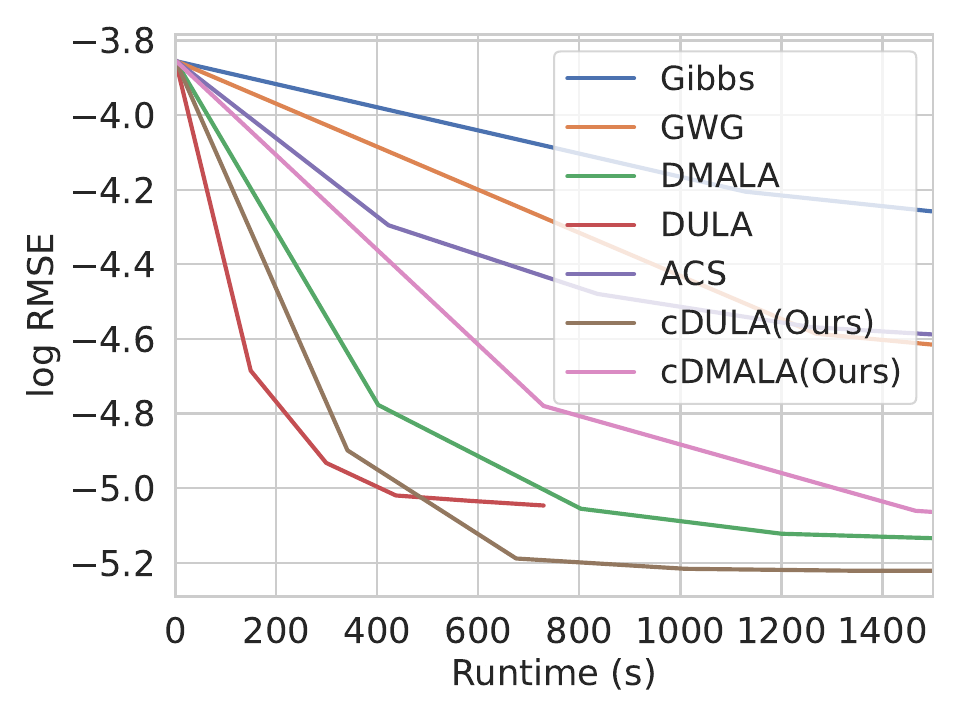}
\\
(a) & (b)
\end{tabular}
}
\caption{Ising model learning results. cDULA outperforms all baselines, finding the true W in a short time and getting a better convergence speed.}
\label{fig:ising-learning}
\end{center}
\end{figure}

\paragraph{Experiment Design}
We construct a training dataset of 2,000 instances by running 1,000,000 steps of Gibbs sampling for each instance. The model is trained by Persistent Constastive Divergence \cite{tieleman2008training} with a buffer size of 256 samples. We also use the Adam optimizer with a learning rate of 0.001. The batchsize is 256. We train all models with an $l_1$ penalty with a penalty coefficient of 0.01 to encourage sparsity. The experiment setting is basically the same as \cite{grathwohl2021oops,zhang22_dlp}.

\paragraph{Results}
Our results are summarized in Figure \ref{fig:ising-learning}. cDULA outperforms all the compared methods, having the smallest RMSE among the baselines given the same number of iterations. Compared to the running time, cDULA also achieves the same log-RMSE in less time, except DULA as cDULA need time to explore the continuous space.
\subsubsection{Learning RBM}
\label{rbm_learn}
We demonstrate the benefits of cDLS on RBMs. We evaluate the learned model using Annealed Importance Sampling (AIS)~\citep{neal2001annealed}. We compare the sampling methods of interest to Block-Gibbs (BG), which utilizes the structure of RBMs well.

\begin{table}[h]
\caption{Log likelihood scores for RBM learning on test data as estimated by AIS. Our method outperforms gradient-based baselines across most datasets. ACS results are mainly taken from \citet{pynadath_gradient-based_2024}.}
\label{T:rbm_learn}
\begin{center}
% \resizebox{\textwidth}{!}{
		\begin{tabular}{@{}l|ccccc|cc@{}}
                \toprule
		Dataset	& BG                    &      GWG   & DULA        & DMALA    & ACS             & cDULA &cDMALA \\  \midrule
		MNIST	&  \textit{-208.76}     &   -372.59  & -271.17     & -234.43  & -249.55& \textbf{-211.24} & -346.90 	\\
		eMNIST	&  \textit{-337.90}     &   -445.68  & -312.12     & -349.85  &-304.96& \textbf{-289.91} & -297.70 	\\
		kMNIST	&  \textit{-347.72}     &   -519.72  & -381.27     & -452.43  &-407.39& \textbf{-380.12} & -436.04	\\ 
        Fashion &  \textit{-307.77}     &   -671.03  & -471.35     & -476.21  &-452.37& \textbf{-406.30} & -460.93  \\
		Omniglot&  \textit{-177.83}     &   -338.34  & \textbf{-180.66}       & -267.83  &-220.71&-190.47 & -281.47 	\\ 
		Caltech	&  \textit{-524.34}     &   -593.47  & -538.50     & -731.18  &-396.04& \textbf{-390.88} & -518.73	\\
        \bottomrule
		\end{tabular}
        % }
\end{center}
\end{table}
\paragraph{Experiment Design}
Follow \citet{pynadath_gradient-based_2024}, We use the same RBM structure as the sampling task, with 500 hidden units and 784 visible units. However, we apply the samplers of interest to the PCD algorithm introduced by \citet{tieleman2008training}. The model parameters are tuned via the Adam optimizer \cite{kingma2014adam} with a learning rate of .001.

In order to evaluate the learned RBMs, we run AIS with Block-Gibbs as the sampler to calculate the log likelihood values for the models \citet{neal2001annealed}. We run AIS for 100,000 steps, which is adequate given the efficiency of Block Gibbs for this specific model. The results are shown in Table \ref{T:rbm_learn}.

\paragraph{Results}
From Table~\ref{T:rbm_learn}, we note that our methods outperform the baselines on most of the datasets. Since the structure of Omniglot is quite different from the other datasets (illustrated in Figure~\ref{fig:datasets-generate}), it leads to insufficiency of exploration when using the same $\alpha_0$. This reveals that there should be a more adaptive approach to parameter tuning for different datasets, and we leave this for future work.

\begin{table}[tb]
\caption{Experiment results with binary Bayesian neural networks on different datasets.}
\label{T:bnn}
\begin{center}
\resizebox{\textwidth}{!}{
		\begin{tabular}{@{}l|ccccc|cc@{}}
		\toprule
\multirow{2}{*}{Dataset}&  \multicolumn{7}{c}{Training Log-likelihood ($\uparrow$)}\\
\cline{2-8}
		& Gibbs  &  GWG &DULA & DMALA &ACS& cDULA & cDMALA \\ 
        \midrule
		COMPAS & \textbf{-0.3102}\fs{0.0029}  & -0.3104\fs{0.0022} & -0.3295\fs{0.0049}  & -0.3122\fs{0.0011}  &-0.3163\fs{0.0002}&-0.3431\fs{0.0001} & -0.3132\fs{0.0033}  \\
        News   & -0.2132\fs{0.0013}  & -0.2121\fs{0.0023} &-0.2116\fs{0.0013}   & -0.2109\fs{0.0001} & -0.2099\fs{0.0071}&-0.2107\fs{0.0001} & \textbf{-0.2098}\fs{0.0033}  \\
        Adult  & -0.3631\fs{0.0007}  & -0.3249\fs{0.0010} & -0.3051\fs{0.0001}  & -0.2950\fs{0.0042} & -0.3040\fs{0.0014}&\textbf{-0.2900}\fs{0.0002} &-0.3008\fs{0.0030}  \\
		Blog   & -0.3746\fs{0.0021}  & -0.3247\fs{0.0004} & -0.2705\fs{0.0023}  & -0.2603\fs{0.0031}  &-0.2654\fs{0.0043}&\textbf{-0.2601}\fs{0.0006} & -0.2607\fs{0.0009}  \\
        \bottomrule
        \toprule
        \multirow{2}{*}{Dataset}&  \multicolumn{7}{c}{Test RMSE ($\downarrow$)} \\ \cline{2-8}
    	& Gibbs  & GWG &  DULA & DMALA & ACS & cDULA & cDMALA\\
        \midrule
        COMPAS &0.4795\fs{0.0034}  & 0.4774\fs{0.0037} & 0.4848\fs{0.0013}  & 0.4775\fs{0.0029}  & 0.4750\fs{0.0039}& \textbf{0.4674}\fs{0.0029}& 0.4789\fs{0.0036}  \\
        News   &0.0964\fs{0.0022}  & 0.0975\fs{0.0046} & 0.0994\fs{0.0011}  & 0.0946\fs{0.0030}  & 0.0992\fs{0.0099}& 0.0932\fs{0.0001}& \textbf{0.0905}\fs{0.0009}  \\
        Adult  &0.4284\fs{0.0022}  & 0.4044\fs{0.0004} & 0.3900\fs{0.0016}  & 0.3853\fs{0.0003}  & 0.3919\fs{0.0072}& \textbf{0.3793}\fs{0.0002}& 0.3869\fs{0.0035} \\
		Blog   &0.4040\fs{0.0009}  & 0.3564\fs{0.0057} & 0.3186\fs{0.0037}  & 0.3130\fs{0.0019}  & 0.3168\fs{0.0030}& \textbf{0.3077}\fs{0.0040}& 0.3099\fs{0.0004}  \\
\bottomrule
\end{tabular}
}
\end{center}
\end{table}

\subsection{Binary Bayesian Neural Networks}
\label{BNN}
Since MCMC-based methods are naturally suited for Bayesian inference, we further apply our approach to Bayesian neural networks (BNNs), where sampling efficiency plays a crucial role in model performance. Bayesian neural networks are known to provide reliable uncertainty estimation and strong predictive performance in deep learning~\citep{hernandez2015probabilistic,zhang2019cyclical,liu2021sampling}. Meanwhile, binary neural networks~\citep{courbariaux2016binarized,rastegari2016xnor,liu2021post}, in which weights are restricted to $\{-1, 1\}$, offer significant computational and memory advantages. To combine the strengths of both paradigms, we study binary Bayesian neural networks trained via discrete sampling. We perform regression experiments on four UCI datasets~\citep{Dua:2019}, where the energy function is defined as
\begin{equation*}
U(\theta) = -\sum_{i=1}^N \|f_{\theta}(x_i) - y_i\|_2^2,
\end{equation*}
with $D = \{(x_i, y_i)\}_{i=1}^N$ denoting the training dataset, and $f_{\theta}$ representing a two-layer neural network with \texttt{Tanh} activation and 500 hidden units.
\paragraph{Details of the Datasets}
(1) COMPAS: COMPAS \cite{compas} is a dataset containing the criminal records of 6,172 individuals arrested in Florida. The task is to predict whether the individual will commit a crime again in 2 years. We use 13 attributes for prediction. (2) News: Online News Popularity Data Set contains 39,797 instances of the statistics on the articles published by a website. The task is to predict the number of clicks in several hours after the articles are published. (3) Adult: Adult Income Dataset is a dataset containing the information of US individuals from the 1994 census. The prediction task is to predict whether an individual makes more than 50K dollars per year. The dataset contains 44,920 data points. (4) Blog: Blog Feedback \cite{buza2014feedback} is a dataset containing 54,270 data points from blog posts. The raw HTML documents of the blog posts were crawled and processed. The prediction task associated with the data is the prediction of the number of comments in the upcoming 24 hours. The feature of the dataset has 276 dimensions.
\paragraph{Details on Training}
We run 10 chains in parallel and collect the samples at the end of training. All datasets are randomly partitioned into 80\% for training and 20\% for testing. The features and the predictive targets are normalized to (0,1). We set $\alpha = 0.1,\alpha_0 = 0.01$ for all datasets. We use a uniform prior over the weights. We train the Bayesian neural network for 2,000 steps. We use the full-batch training for the results so that Gibbs, GWG and DLP are also applicable. Beyond this, we could also get a stochastic variant for cDLS. 

\paragraph{Results} From Table~\ref{T:bnn}, we observe that our methods significantly outperform other gradient-based discrete samplers on all datasets except COMPAS, as there are fewer data samples. This phenomenon could also be found in \citet{zhang22_dlp}. These results demonstrate that our methods converge fast for high-dimensional distributions, due to the ability to explore the parameter space using gradient, and suggest that our methods are compelling for training low-precision Bayesian neural networks where weights are discrete. Additionally, our method shows superior generalization for data, as RMSE on test datasets is significantly decreased while the training likelihood is almost equal.

\fi
\end{document}